%% file: main.tex
\documentclass[journal]{IEEEtran}
\usepackage{cite}
\usepackage{amsmath,amssymb,amsthm}
\usepackage{graphicx}
\usepackage{array}
\usepackage{algorithm}
\usepackage{algpseudocode}
\usepackage{url}
\usepackage{xcolor}
\usepackage{CJKutf8}
\usepackage{tikz}
\usetikzlibrary{arrows.meta,positioning,shapes.geometric,fit,calc}
\input{figstyle}
\input{numbers}

\input{numbers_fig}
\input{numbers_check}

\input{numbers_relabel}

\usepackage[hidelinks]{hyperref}

\newcommand{\zh}[1]{\begin{CJK*}{UTF8}{gbsn}#1\end{CJK*}}
\input{title}

\usepackage{pdfpages}
\begin{document}

\title{\papertitle}

\input{authors}

\markboth{Preprint}{Preprint}

\maketitle

\input{abstract}

\begin{IEEEkeywords}
Hawkes process, matrix-based evolutionary computation, rumor control, intervention scheduling.
\end{IEEEkeywords}

\input{sec_intro}
\input{sec_related}
\input{sec_model}
\input{sec_problem}
\input{sec_method}
\input{sec_data}
\input{sec_results}
\input{sec_discussion}
\input{sec_conclusion}

\bibliographystyle{IEEEtran}
\bibliography{refs}

\clearpage
\includepdf[pages=-]{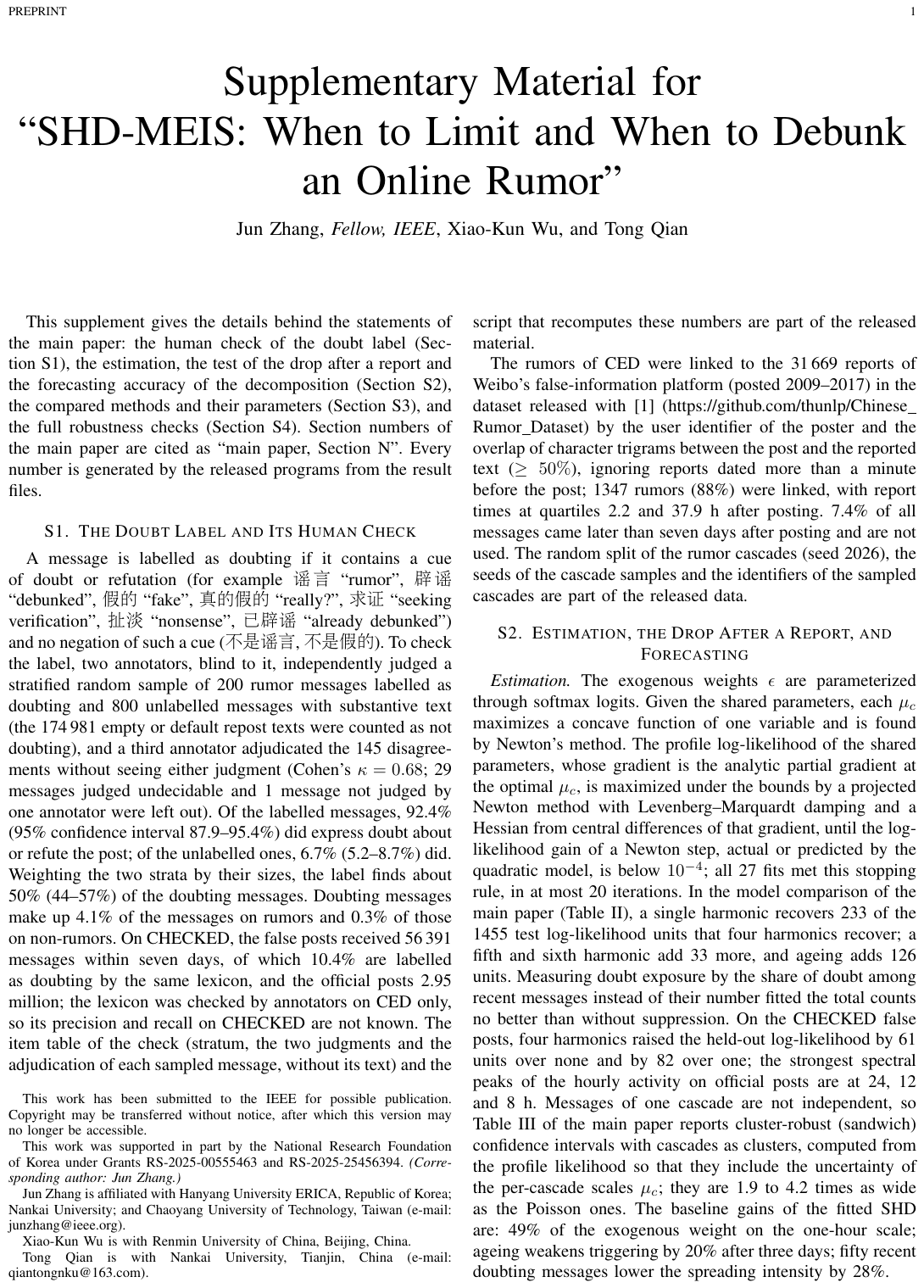}
\end{document}

%% file: figstyle.tex
\usepackage{pgfplots}
\pgfplotsset{compat=1.18}
\usepgfplotslibrary{groupplots,fillbetween,statistics}
\definecolor{cOurs}{HTML}{2A6FBB}\definecolor{cOrange}{HTML}{D2691E}\definecolor{cGreen}{HTML}{3A9A5B}\definecolor{cPurple}{HTML}{8A5BB0}
\definecolor{cGrey}{HTML}{888888}\definecolor{cOpt}{HTML}{9AA7B8}\definecolor{cRule}{HTML}{C9C9C9}\definecolor{cLight}{HTML}{9ECAE1}\definecolor{cRed}{HTML}{AA2222}
\pgfplotsset{shd/.style={font=\scriptsize, tick label style={font=\scriptsize}, label style={font=\scriptsize}, title style={font=\scriptsize},
  legend style={font=\tiny, draw=none, fill=none}, axis lines*=left, tick align=outside, major tick length=2pt, every axis plot/.append style={line join=round}}}

%% file: numbers.tex
\newcommand{\VnRumor}{1538}
\newcommand{\VnNonrumor}{1849}
\newcommand{\VnCasc}{3387}
\newcommand{\VmsgRumor}{452\,321}
\newcommand{\VmsgNonrumor}{728\,438}
\newcommand{\VmsgMillion}{1.18}

\newcommand{\VnLinked}{1347}
\newcommand{\VlinkedPct}{88}
\newcommand{\VrepMedH}{9.8}

\newcommand{\VafterRepPct}{28}
\newcommand{\VdoubtRumorPct}{4.1}

\newcommand{\VchFalse}{344}
\newcommand{\VchOfficial}{1760}

\newcommand{\VnTrain}{1076}
\newcommand{\VnTest}{462}
\newcommand{\VlossHone}{30\,270}

\newcommand{\VpctJoneOfFour}{16}

\newcommand{\VepsTen}{45}

\newcommand{\VbrSS}{0.93}
\newcommand{\VpctSSinHour}{76}
\newcommand{\VbrDD}{0.64}
\newcommand{\VbrSD}{0.88}

\newcommand{\VageDay}{16}

\newcommand{\VsuppFive}{14}
\newcommand{\VsuppTwenty}{22}

\newcommand{\VrhyMin}{0.51}
\newcommand{\VrhyMinAt}{3:10}
\newcommand{\VrhyMax}{1.41}
\newcommand{\VrhyMaxAt}{8:08}
\newcommand{\VrhySecondAt}{22:05}

\newcommand{\VgammaStep}{0.234}
\newcommand{\VpctStep}{21}
\newcommand{\VgammaPlacebo}{0.208}
\newcommand{\VgammaPlaceboLo}{0.184}
\newcommand{\VgammaPlaceboHi}{0.232}

\newcommand{\VnPlacebo}{1076}

\newcommand{\VnBone}{150}
\newcommand{\VwinMinBone}{147}

\newcommand{\VholmBone}{10^{-24}}
\newcommand{\VMeisBone}{52.8}
\newcommand{\VEtgBone}{53.2}
\newcommand{\VEtBone}{52.5}
\newcommand{\VSgBone}{49.9}
\newcommand{\VCmaBone}{47.8}
\newcommand{\VDeBone}{50.0}

\newcommand{\VPeakBone}{44.2}
\newcommand{\VPrimeBone}{-18.9}

\newcommand{\VEtgWBone}{2}
\newcommand{\VEtgLBone}{148}

\newcommand{\VEtgGapBone}{0.4}
\newcommand{\VEtgSideBone}{below}

\newcommand{\VnA}{100}

\newcommand{\VMeisA}{42.2}
\newcommand{\VEtgA}{42.5}
\newcommand{\VEtA}{42.2}
\newcommand{\VSgA}{38.1}
\newcommand{\VCmaA}{37.0}
\newcommand{\VDeA}{39.7}

\newcommand{\VEtLA}{77}

\newcommand{\VrepMedA}{6.4}

\newcommand{\VconvMeisThousand}{51.5}

\newcommand{\VsecMeis}{0.14}

\newcommand{\VsimUs}{27}
\newcommand{\VsgOneWindow}{150}
\newcommand{\VtwoWinBone}{132}

\newcommand{\VsecondMorning}{128}
\newcommand{\VthrOnly}{49.2}
\newcommand{\VsplitGain}{2.9}
\newcommand{\VdebGain}{0.6}

\newcommand{\VdebTotMed}{6.1}

\newcommand{\VasapDebOnly}{17}

\newcommand{\VnAbl}{150}

\newcommand{\VLadCtbGain}{-5.1}

\newcommand{\VLadRowGain}{0.0}

\newcommand{\VLadBlockGain}{3.1}

\newcommand{\VLadStartGain}{3.3}

\newcommand{\VLadMeisGain}{1.5}

\newcommand{\VLadMeisPv}{10^{-22}}
\newcommand{\VablMeisTenK}{53.1}

\newcommand{\VnSweep}{80}
\newcommand{\VlevTzero}{42}
\newcommand{\VlevTtwo}{21}
\newcommand{\VlevTsix}{10}

\newcommand{\VprevSix}{40}

\newcommand{\VprevTwentyFour}{12}

\newcommand{\VpuShare}{94.8}

\newcommand{\VpuDraws}{50}

\newcommand{\VsChkEtg}{61.6}

\newcommand{\VsChkMeis}{61.6}

\newcommand{\VsChkCma}{61.5}

\newcommand{\VetgEvalMinBone}{271\,350}
\newcommand{\VetgEvalMaxBone}{407\,917}
\newcommand{\VetgEvalRatioBone}{54}

\newcommand{\VpxBiasMedMain}{3.1}

\newcommand{\VpxMeisMcMain}{52.7}

\newcommand{\VpxEtgMcMain}{53.1}

\newcommand{\VpxAgreeSgMain}{127}
\newcommand{\VpxAgreeSgNMain}{143}

\newcommand{\VmsHetMEIS}{42.7}

\newcommand{\VmsHetCMAES}{43.4}

\newcommand{\VsWThreeMeis}{56.2}
\newcommand{\VsWThreeN}{150}
\newcommand{\VsWThreeSg}{54.6}

\newcommand{\VsWThreeDeS}{56.2}
\newcommand{\VsWThreeWDeS}{75}

\newcommand{\VsWThreeLeadBest}{2.3}

\newcommand{\VsWFourMeis}{58.3}

\newcommand{\VsWFourSg}{57.6}

\newcommand{\VsWFourDeS}{58.2}

\newcommand{\VsWFourLeadDeS}{0.1}

\newcommand{\VsWFourLeadBest}{2.3}

\newcommand{\VinitDeSTwo}{52.6}

\newcommand{\VinitGapDeSTwo}{0.2}

%% file: numbers_fig.tex
\newcommand{\VschedClock}{18:52}

%% file: numbers_check.tex
\newcommand{\VannNlab}{200}

\newcommand{\VannNunlabS}{800}

\newcommand{\VannKappa}{0.68}

\newcommand{\VannPrec}{92.4}

\newcommand{\VannRec}{50}

%% file: numbers_relabel.tex
\newcommand{\VrlMeis}{53.2}
\newcommand{\VrlEtg}{53.5}
\newcommand{\VrlSg}{49.7}

%% file: title.tex
\newcommand{\papertitle}{SHD-MEIS: When to Limit and When to Debunk an Online Rumor}

%% file: authors.tex
\author{Jun Zhang,~\IEEEmembership{Fellow,~IEEE}, Xiao-Kun Wu, and Tong Qian%
\thanks{This work has been submitted to the IEEE for possible publication. Copyright may be transferred without notice, after which this version may no longer be accessible.}%
\thanks{This work was supported in part by the National Research Foundation of Korea under Grants RS-2025-00555463 and RS-2025-25456394. \emph{(Corresponding author: Jun Zhang.)}}%
\thanks{Jun Zhang is affiliated with Hanyang University ERICA, Republic of Korea; Nankai University; and Chaoyang University of Technology, Taiwan (e-mail: junzhang@ieee.org).}%
\thanks{Xiao-Kun Wu is with Renmin University of China, Beijing, China.}%
\thanks{Tong Qian is with Nankai University, Tianjin, China (e-mail: qiantongnku@163.com).}}

%% file: abstract.tex
\begin{abstract}
Containing an online rumor requires deciding when to limit its visibility and when to rebut it. Models that treat the discussion as one stream do not show which part of it an intervention changes. This paper views the discussion as Fourier analysis views a waveform, as a weighted superposition of components, and estimates the components and schedules interventions on them. A spectral--Hawkes decomposition writes the intensities of spreading and doubting messages as the response to the original post plus waves triggered by earlier messages, multiplied by a daily rhythm whose logarithm is a Fourier series, with spreading suppressed by visible doubt. On the fitted decomposition, a throttling window lowers the weights of the spreading components and a debunk post injects a wave of doubt, so containment becomes a scheduling problem under operational limits. A matrix-based evolutionary scheduler encodes a schedule as a channel-by-time matrix, starts from a leverage map that measures when each action pays, and evolves schedules by channel-wise and time-block variation, with decoding that enforces the limits. The schedules act at once, follow the rhythm of attention and debunk sparingly and early. On held-out Weibo rumor cascades, the scheduler's mean reduction in both main scenarios is within half a percentage point of exhaustive window enumeration with greedy debunking, at a fraction of the cost; it beats structured greedy, rule-based and general-purpose optimizers with default starts, also with more windows, and differential evolution matches it from its leverage map.
\end{abstract}

%% file: sec_intro.tex
\section{Introduction}\label{sec:intro}

Fourier analysis writes a waveform as a weighted sum of components; change the weights, or add a component at the right phase, and the waveform changes in a predictable way. Online public opinion about an event can be viewed in the same way. The number of people discussing a rumor hour by hour is the sum of many waves: the response to the original post, cascades triggered by influential reposts and a counter-current of people who doubt or refute the story, all riding on the daily rhythm of attention. If these components and their weights can be estimated from data, containing a rumor becomes a well-posed problem: weaken the components that spread it, strengthen those that correct it, and inject new waves, such as debunks, at the moments where they have the most effect.

Three difficulties stand between this view and a usable method. First, the components are not sinusoids. A cascade is a burst that rises and decays, so frequency bands do not correspond to sources; the components must be propagation waves with their own shapes, and only the daily rhythm is genuinely periodic. Second, the components interact. Messages trigger further messages, so a small change early is amplified, and doubt competes with spreading for the same attention rather than cancelling it like a wave of opposite sign. Third, the controls that platforms and fact-checkers have are discrete and constrained: a post is folded for a window of hours, a rebuttal is posted a few times, and each action has a cost. Choosing when and how strongly to act is then a combinatorial, non-separable problem over a model that can only be simulated.

This paper resolves the three difficulties in turn (Fig.~\ref{fig:pipeline}).
\input{fig_pipeline}
\begin{enumerate}
\item \emph{A decomposition that can be fitted.} The spectral--Hawkes decomposition (SHD) writes the intensities of spreading and doubting messages as exogenous and triggered propagation waves with multi-scale kernels, multiplied by a daily rhythm whose logarithm is a Fourier series, with spreading suppressed multiplicatively by visible doubt (Section~\ref{sec:model}). Each propagation component has a weight and, through its kernel, a frequency response, and all parameters are estimated from the timestamped messages of individual cascades.
\item \emph{Controls that act on the components.} A throttling window re-weights the spreading components and a debunk post injects a new wave; scheduling the two jointly under operational limits is posed as an optimization problem on the fitted model (Section~\ref{sec:problem}).
\item \emph{A scheduler that respects the structure.} The matrix-based evolutionary intervention scheduler (MEIS) encodes a schedule as a channel-by-time matrix, starts from a leverage map that measures when each action pays, and evolves schedules by channel-wise and time-block variation, with a decoder that enforces the limits (Section~\ref{sec:method}).
\end{enumerate}

The experiments (Section~\ref{sec:results}) use \VnCasc{} Weibo cascades with \VmsgMillion{} million messages and a second dataset. They support the decomposition: the log-rhythm needs several harmonics, and doubt is double-edged, since visible doubt suppresses spreading while doubting messages also trigger further spreading. They show that MEIS solves the scheduling problem efficiently: with 5000 evaluations its mean reduction in the two main scenarios is within half a percentage point of exhaustive window enumeration with greedy debunking, which needs at least \VetgEvalRatioBone{} times as many; it is ahead of greedy, rule-based and six general-purpose optimizers with their default starts, also with three and four windows; and its leverage-guided start lifts differential evolution to the same level. And they show what the schedules teach under the fitted model: act at once, follow the rhythm of attention, and debunk sparingly and early. Checks under stochastic simulation, parameter uncertainty and generators outside the model family show that the ranking of search over whole schedules above structured greedy and rule-based ones survives the model errors tested. The code, processed data and result files are released with the paper.

%% file: fig_pipeline.tex
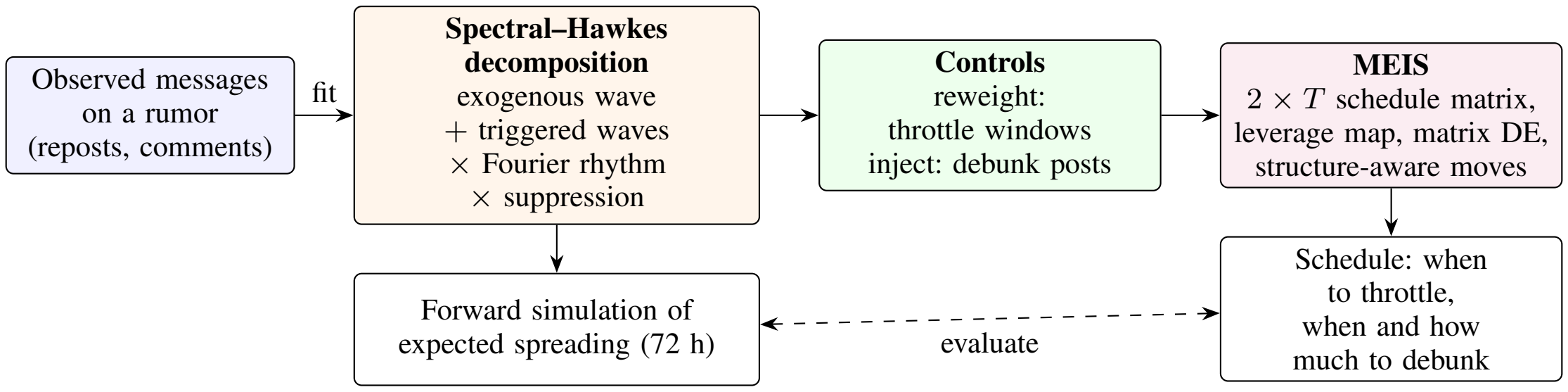
\begin{figure*}[t]
\centering
\begin{tikzpicture}[font=\footnotesize, >=Stealth,
  box/.style={draw, rounded corners=2pt, align=center, minimum height=1.05cm, inner sep=3pt, fill=#1},
  box/.default=white]
\node[box=blue!6, text width=2.5cm] (obs) {Observed messages\\ on a rumor\\ (reposts, comments)};
\node[box=orange!8, right=0.55cm of obs, text width=3.6cm] (shd) {\textbf{Spectral--Hawkes decomposition}\\ exogenous wave $+$ triggered waves\\ $\times$ Fourier rhythm $\times$ suppression};
\node[box=green!7, right=0.55cm of shd, text width=3.0cm] (ctl) {\textbf{Controls}\\ reweight: throttle windows\\ inject: debunk posts};
\node[box=purple!7, right=0.55cm of ctl, text width=3.0cm] (meis) {\textbf{MEIS}\\ $2\times T$ schedule matrix,\\ leverage map, matrix DE,\\ structure-aware moves};
\node[box, below=0.45cm of meis, text width=3.0cm] (out) {Schedule: when to throttle,\\ when and how much to debunk};
\node[box, below=0.45cm of shd, text width=3.6cm] (sim) {Forward simulation of\\ expected spreading (72~h)};
\draw[->] (obs) -- node[above]{fit} (shd);
\draw[->] (shd) -- (ctl);
\draw[->] (ctl) -- (meis);
\draw[->] (meis) -- (out);
\draw[->] (shd) -- (sim);
\draw[<->, dashed] (sim) -- node[below]{evaluate} (out);
\end{tikzpicture}
\caption{Overview. The decomposition is fitted to observed cascades; a schedule of throttling windows and debunk posts is evaluated by running the fitted model forward, and MEIS searches for the best schedule.}
\label{fig:pipeline}
\end{figure*}

%% file: sec_related.tex
\section{Related Work}\label{sec:related}

\emph{Point-process models of propagation and their control.} Self-exciting (Hawkes) processes~\cite{hawkes1971spectra} model a repost cascade as the original post plus offspring triggered by it and by earlier reposts~\cite{rizoiu2017tutorial,zhao2015seismic}. The daily rhythm has mostly entered them as a single 24-hour sinusoid~\cite{kobayashi2016tideh,murayama2021modeling}; Meagher and Friel use two harmonics for Reddit threads, with one kernel per message type and no distinction between supporting and doubting replies~\cite{meagher2025superspreading}, and Hawkes processes have modeled the stances of tweets in rumor threads without a rhythm~\cite{lukasik2016hawkes}. Control on such models sets exogenous incentives~\cite{farajtabar2014shaping}, allocates per-stage budgets of mitigating activity on a fitted Hawkes model, constant within each stage and without rhythm or throttling windows~\cite{farajtabar2017fake}, steers posting times~\cite{zarezade2018steering}, decides what to send to fact-checkers and when~\cite{kim2018leveraging}, or learns mitigation policies~\cite{goindani2020social}. Combinations of interventions have been evaluated on fitted models~\cite{bakcoleman2022combining}, and the harm prevented by moderation has been related to its delay~\cite{schneider2023effectiveness}. On compartmental and node-based rumor models, optimal and game-theoretic control combines truth dissemination with the temporary quarantine of believers, regulation or filtering~\cite{ding2021efficient,gan2025hybrid,khanduzi2025effective}; rumor blocking removes nodes~\cite{yang2023rumor} or links~\cite{jiang2022rumordecay}, and anti-rumor seeds can be chosen under deadlines~\cite{manouchehri2022temporal}. In these works counter-activity enters additively, removes users or moves people between compartments. Ding et al.\ time periodic quarantines~\cite{ding2021efficient} and Gan et al.\ fit hourly counts of two rumor events~\cite{gan2025hybrid}, but to our knowledge no intervention study combines a multi-harmonic rhythm fitted to the timestamped messages of individual cascades with scheduling the down-weighting of the spreading stream in time windows jointly with timed counter-waves under operational limits.

\emph{Corrections and their timing.} Rumors and corrections compete for the same attention~\cite{budak2011limiting}. On Weibo during COVID-19, official refutations moderated how users forwarded unverified news for up to 72~h, and for negative news this effect peaked within 12~h~\cite{lu2022study}. Community Notes on X cut reposts sharply once attached but little over a post's lifetime, largely because much engagement occurs before a note is attached~\cite{slaughter2025community}, and their roll-out did not measurably reduce engagement with misinformation~\cite{chuai2024community}; corrections improve belief accuracy more after exposure than before~\cite{brashier2021timing}, and quarantining misinformation communities reduces the misinformation posted in them~\cite{mudambi2025fighting}. These findings motivate both control channels studied here and the emphasis on timing.

\emph{Evolutionary computation for propagation control.} Evolutionary algorithms allocate limited control resources to the nodes of a network against virus spreading~\cite{zhao2021virus} and optimize control over time: stage-wise clarification channels on a node-level epidemic-type model partly fitted to one aggregate rumor curve~\cite{wang2023dynamic} and schedules of non-pharmaceutical interventions against a data-driven predictor~\cite{miikkulainen2021prediction}. To our knowledge, none schedules interventions on a point-process model fitted to individual cascades. Matrix-based evolutionary computation represents a population as matrices and evolves it with matrix operations~\cite{zhan2022matrix}, for example in large-scale continuous optimization~\cite{jiang2026matrix} and routing~\cite{li2024maco}. In MEIS each individual is itself a matrix of control channels by time slots, so the variation operators can act on rows and time blocks that carry meaning; Section~\ref{sec:res-ctl} measures what each element contributes rather than crediting the representation by itself.

%% file: sec_model.tex
\section{Spectral--Hawkes Decomposition}\label{sec:model}

\subsection{Streams, Bins and Intensities}
A cascade $c$ starts with an original post at time $0$. Its reposts and comments are split into two streams: spreading messages ($S$) and doubting messages ($D$), the latter expressing doubt about or refuting the post (Section~\ref{sec:data}). Time is divided into bins of $\Delta=10$~min, and $n^X_c(i)$ counts the messages of stream $X\in\{S,D\}$ in bin $i$. Given the history, the counts are conditionally independent and Poisson with intensities
\begin{align}
\lambda^S_c(i)&=\rho_c(i)\,e^{-\kappa x_c(i)}\Big[\mu_c\,e(i)\notag\\
&\quad+A(i)\sum_{m=1}^{M}\big(a^{SS}_m K^S_{c,m}(i)+a^{SD}_m K^D_{c,m}(i)\big)\Big],\label{eq:lamS}\\
\lambda^D_c(i)&=\rho_c(i)\Big[\zeta\mu_c\,e(i)\notag\\
&\quad+A(i)\sum_{m=1}^{M}\big(a^{DS}_m K^S_{c,m}(i)+a^{DD}_m K^D_{c,m}(i)\big)\Big].\label{eq:lamD}
\end{align}
Each factor is one component of the decomposition; Table~\ref{tab:notation} lists the notation.
\input{tab_notation}

\emph{Exogenous wave.} $\mu_c e(i)$ is the response to the original post itself, with $\mu_c$ the exogenous amplitude of cascade $c$: $e(i)=\sum_{l}\epsilon_l\big(e^{-i\Delta/\theta_l}-e^{-(i+1)\Delta/\theta_l}\big)$ is a mixture of exponential waves with time scales $\theta_l\in\{10\,\text{min},1\,\text{h},6\,\text{h},1\,\text{d}\}$ and weights $\epsilon$ on the simplex, and $\mu_c$, specific to the cascade, is its baseline exogenous amplitude (the expected number of direct spreading responses if the rhythm and suppression factors were equal to one); $\zeta$ is the baseline ratio of doubting to spreading direct responses.

\emph{Triggered waves.} Every earlier message triggers further messages through kernels with time scales $\tau_m\in\{20\,\text{min},2\,\text{h},12\,\text{h},3\,\text{d}\}$:
\begin{equation}\label{eq:kernel}
K^X_{c,m}(i)=r_m K^X_{c,m}(i-1)+(1-r_m)\,n^X_c(i-1),
\end{equation}
where $r_m=e^{-\Delta/\tau_m}$ and all states start at zero, so that $a^{YX}_m$ is the baseline gain of the component: the expected number of $Y$ messages that one $X$ message would trigger on time scale $\tau_m$ if the rhythm, suppression and ageing factors were all equal to one. The number it actually triggers is smaller or larger by those factors, which depend on the clock hour and on the history. The four weight vectors $a^{SS},a^{SD},a^{DS},a^{DD}$ are the weights of the propagation components; $\sum_m a^{SS}_m$ is the baseline branching ratio of spreading.

\emph{Rhythm.} The attention of users rises and falls over the day. With $h_c(i)$ the Beijing clock hour at bin $i$,
\begin{equation}\label{eq:rhythm}
\rho_c(i)=\exp\Big(\sum_{j=1}^{J}\alpha_j\cos\tfrac{2\pi j h_c(i)}{24}+\beta_j\sin\tfrac{2\pi j h_c(i)}{24}\Big),
\end{equation}
a positive periodic rhythm whose logarithm is a Fourier series with $J$ harmonics (periods 24, 12, 8, 6~h for $J=4$); it multiplies every component. $J$ sets the complexity of the log-rhythm; the rhythm itself, the exponential of the series, may contain higher harmonics.

\emph{Suppression.} Doubt visible in the thread may deter further spreading. Let $R^D_c(i)=e^{-\Delta/\tau_\psi}R^D_c(i-1)+n^D_c(i-1)$ be the number of doubting messages of about the last two hours ($\tau_\psi=2$~h). The doubt exposure is $x_c(i)=\ln\big(1+R^D_c(i)\big)$, so that the factor $e^{-\kappa x_c(i)}=(1+R^D_c(i))^{-\kappa}$ lowers the spreading intensity when $\kappa>0$, with diminishing returns in the number of doubting messages. Measuring exposure by the share of doubt among recent messages instead fitted worse (Section~\ref{sec:results}).

\emph{Ageing.} Attention to a post fades as the post gets older, so the triggered waves are weakened by $A(i)=(1+i\Delta/1\,\text{h})^{-\eta}$, with $\eta\ge0$.

\emph{A step at the report (for testing only).} To ask whether spreading drops after a rumor is reported to Weibo's false-information platform at time $t^{\mathrm{rep}}_c$, the spreading intensity can be multiplied by $e^{-\gamma s_c(i)}$ with $s_c(i)=\mathbb{I}[i\Delta\ge t^{\mathrm{rep}}_c+\delta]$, where $\mathbb{I}[\cdot]$ is the indicator function and $\delta=0$ places the step at the report (the supplementary material, Section~S2, also shifts it). Report times are known only in hindsight, so this term is used only for that test (Section~\ref{sec:res-model}).

\subsection{The Decomposition in the Frequency Domain}
Without suppression and ageing, \eqref{eq:lamS}--\eqref{eq:lamD} are a bivariate Hawkes process in discrete time whose baseline is the exogenous wave, modulated by the rhythm. Two Fourier views follow. First, the logarithm of the rhythm is a Fourier decomposition of daily attention, and its harmonics are estimated jointly with the propagation components rather than read from raw activity, which mixes the rhythm with the times at which posts appear. Second, each triggering kernel acts as a linear filter on the message counts: in the discrete time of \eqref{eq:kernel}, a kernel with weights $a_m$ has the frequency response $\Phi(f)=\sum_m a_m(1-r_m)e^{-\mathrm{i}\omega}/(1-r_m e^{-\mathrm{i}\omega})$ with $\omega=2\pi f\Delta$, defined up to the Nyquist frequency $1/(2\Delta)$, whose gain at $f=0$ is the total weight $\sum_m a_m$ and whose cut-off tells how fast it acts. For a stationary linear auxiliary model with a constant baseline, no rhythm, suppression or ageing, and a $2\times2$ matrix $\boldsymbol{\Phi}(f)$ of the responses $\Phi_{YX}$ of $Y$ to $X$ whose gain $\boldsymbol{\Phi}(0)$ has spectral radius below one, the counts are a linear filter of their innovations, which are uncorrelated with variances equal to the mean counts $\bar{\mathbf{n}}$; their spectral density matrix, as a density in $\omega$, is therefore $(2\pi)^{-1}[\mathbf{I}-\boldsymbol{\Phi}(f)]^{-1}\mathrm{diag}(\bar{\mathbf{n}})[\mathbf{I}-\boldsymbol{\Phi}(f)]^{-\mathrm{H}}$, a discrete-time counterpart of the spectra of Hawkes, who solves them in closed form for exponential kernels~\cite{hawkes1971spectra}; the fitted cascade model starts at the original post and is nonstationary, so here the responses describe the kernels, not the spectrum of the full process. Weakening a component while a control is active, as the throttling of Section~\ref{sec:problem} does, scales its gain for that time; injecting a message adds an impulse whose response the same filters shape.

\subsection{Estimation}
The parameters are the rhythm coefficients $(\alpha_j,\beta_j)$, the exogenous weights $\epsilon$, the kernel weights $a\ge0$, $\zeta$, $\kappa$ and $\eta$, shared across cascades, and one $\mu_c$ per cascade. We maximize the Poisson log-likelihood over the first seven days of each cascade: given the shared parameters, each $\mu_c$ maximizes a concave function of one variable, and the resulting profile log-likelihood of the shared parameters is maximized by a projected Newton method; every fit of this paper met the stopping rule (supplementary material, Section~S2). Model variants are compared on held-out cascades, for which the shared parameters are fixed and only $\mu_c$ is fitted.

%% file: tab_notation.tex
\begin{table}[t]
\centering
\caption{Notation of the Decomposition and of the Scheduling Problem}
\label{tab:notation}
\setlength{\tabcolsep}{2pt}
\scriptsize
\begin{tabular}{l@{\hskip 4pt}p{0.62\columnwidth}}
\hline
Symbol & Meaning \\
\hline
$c$, $i$, $\Delta$ & cascade; 10-min bin; bin length ($\Delta=10$~min) \\
$S$, $D$; $n^X_c(i)$ & spreading and doubting streams; messages of stream $X$ in bin $i$ \\
$\lambda^S_c(i)$, $\lambda^D_c(i)$ & intensities of the two streams \eqref{eq:lamS}--\eqref{eq:lamD} \\
$\mu_c$; $e(i)$, $\epsilon_l$, $\theta_l$ & exogenous amplitude of $c$; exogenous wave, its weights and time scales \\
$\tau_m$, $r_m$, $K^X_{c,m}(i)$ & kernel time scales, decay per bin, kernel states \eqref{eq:kernel} \\
$a^{YX}_m$ & baseline gain of the component $X\to Y$ on scale $\tau_m$ \\
$\rho_c(i)$; $\alpha_j$, $\beta_j$, $J$ & daily rhythm \eqref{eq:rhythm}; Fourier coefficients and number of harmonics of its logarithm \\
$R^D_c(i)$, $x_c(i)$, $\kappa$, $\tau_\psi$ & recent doubt, doubt exposure, suppression strength, exposure window \\
$A(i)$, $\eta$ & ageing factor and rate \\
$\gamma$, $\delta$, $s_c(i)$ & step at the report, its delay and indicator (tests only) \\
$\zeta$ & doubting share of the direct responses \\
\hline
$t_d$, $i_d$; $T$ & decision time and bin; number of hourly slots ($T=72$) \\
$w_t$, $\gamma_T$; $W$, $L$ & throttling indicator and strength; limits on windows and throttled hours \\
$q_t$; $K$, $Q$ & debunk dose in slot $t$; limits on posts and total dose \\
$F(\mathbf{q},\mathbf{w})$, $F_0$, $\bar n^S(i)$ & proxy objective \eqref{eq:obj}, its value without intervention, mean-field counts \\
$\mathbf{X}$; $\mathbf{V}_i$, $\mathbf{F}_1$, $\mathbf{F}_2$ & schedule matrix; MEIS mutant and row-wise scale factors \\
$\ell^D_t$, $\ell^T_t$; $N_p$ & leverage of a debunk and of a window starting in slot $t$; population size \\
\hline
\end{tabular}
\end{table}

%% file: sec_problem.tex
\section{Intervention Scheduling}\label{sec:problem}

\subsection{Controls}
A platform learns of a rumor cascade at decision time $t_d$, either at a fixed delay after posting or at the first bin boundary at or after a user reports it ($t_d=\Delta\lceil t_{\mathrm{rep}}/\Delta\rceil$), and plans for a horizon of $72$~h divided into $T=72$ hourly slots of six bins from bin $i_d=t_d/\Delta$. Two kinds of control act on the fitted decomposition.

\emph{Reweighting.} Throttling the post in slot $t$ ($w_t=1$), for example by folding it or removing it from recommendations, multiplies the spreading intensity, i.e., the weights of all spreading components, by $e^{-\gamma_T}$; the doubting weights and baseline are left unchanged. The data cannot identify $\gamma_T$ (Section~\ref{sec:res-model}), so we set $\gamma_T=0.25$, a 22\% reduction while throttled, and vary it from 0.1 to 0.5. Platforms switch such measures on and off, so throttling must form at most $W$ windows of consecutive slots with a total length of at most $L$ hours.

\emph{Injection.} A debunk post in slot $t$ of size $q_t\ge0$ adds $q_t$ doubting messages to the thread in the first 10-min bin of the slot; like observed messages, they enter the kernel and exposure states at the end of that bin. The dose, in units of observed doubting messages, may be fractional; what a rebuttal is worth in these units is an assumption (Section~\ref{sec:discussion}). Injected doubt raises the exposure $x$ in every case. The forward run keeps the doubting kernel states twice, once feeding $a^{SD}$ and once feeding $a^{DD}$; all other doubting messages, observed or generated by the model, enter both. In the main, comment-type case injected doubt enters only the states feeding $a^{DD}$: it recruits doubting messages, which trigger spreading through $a^{SD}$, but the debunk itself does not re-expose the rumor. Two sensitivity cases (Section~\ref{sec:res-robust}) bracket it: a repost-type debunk, which also enters the states feeding $a^{SD}$, since it shows the post to the reposter's followers, and a label or pinned reply, which enters neither. At most $K$ debunk posts may be made, with total size at most $Q$.

\subsection{Objective}
The schedule $(\mathbf{q},\mathbf{w})$ is evaluated by running the fitted model forward from the observed history at $t_d$, with the counts replaced by their conditional means in the recursion \eqref{eq:lamS}--\eqref{eq:kernel}:
\begin{equation}\label{eq:obj}
\begin{aligned}
\min_{\mathbf{q},\mathbf{w}}\;\;& F(\mathbf{q},\mathbf{w})=\sum_{i=i_d}^{i_d+431}\bar n^S(i)\\
\text{s.t.}\;\;& \mathbf{q}\in\mathbb{R}_{+}^{T},\ \ \|\mathbf{q}\|_0\le K,\ \ \mathbf{1}^\top\mathbf{q}\le Q,\\
& \mathbf{w}\in\mathcal{W}(W,L)\subseteq\{0,1\}^{T},
\end{aligned}
\end{equation}
where $\bar n^S(i)$ is the mean-field count of spreading messages in bin $i$ and $\mathcal{W}(W,L)$ is the set of throttling patterns with at most $W$ windows and $L$ slots. The reduction of a schedule is measured against $F_0=F(\mathbf{0},\mathbf{0})$, the same forward run without intervention. Because the suppression factor is nonlinear in the past counts, $F$ is a deterministic proxy of the expected number of spreading messages in the next 72~h rather than that expectation itself; Section~\ref{sec:res-robust} measures the gap on simulated realizations (a bias of \VpxBiasMedMain\% in the median) and re-evaluates every schedule stochastically. We also study the peak hourly number of spreading messages as an alternative objective (supplementary material, Table~S3). The per-cascade exogenous scale $\mu_c$ is estimated from the messages observed before $t_d$ only. Unless stated otherwise, $Q$ is $10\%$ of the expected spreading messages without intervention, $K=3$, $W=2$ and $L=12$.

The problem is not separable: throttling lowers spreading and hence the doubt it triggers through $a^{DS}$ and the suppression of later spreading, so the value of a window depends on what else is scheduled; a debunk strengthens suppression with diminishing returns but also triggers doubting and spreading messages whose sizes depend on the rhythm and the ageing at that hour; and the window and cardinality constraints make the feasible set combinatorial. A forward run takes about \VsimUs~$\mu$s on one core (Section~\ref{sec:setup}), so we compare optimizers by the number of evaluations of \eqref{eq:obj}.

%% file: sec_method.tex
\section{Matrix-Based Evolutionary Intervention Scheduler}\label{sec:method}

\subsection{Representation and Decoding}
A schedule is a $2\times T$ matrix $\mathbf{X}\in[0,1]^{2\times T}$; row~1 encodes debunks and row~2 throttling, column $t$ the slot. The same decoder serves every optimizer in our comparisons, so all of them search the same space (Algorithm~\ref{alg:decode}). The debunk row keeps its $K$ largest positive entries as posts and scales them to the budget only if they exceed it, so that any dose from zero to the full budget, in one to $K$ posts, has a representation (a row without positive entries decodes to no post); the throttle row is thresholded at $0.5$, its $W$ heaviest runs are kept, and the run ends with the smallest entries are dropped until at most $L$ slots remain. Ties are broken towards the earliest slot. The decoder re-imposes every constraint on every matrix, so each evaluated schedule is feasible whatever the operators produced.

\begin{algorithm}[t]
\caption{Decoding a schedule matrix}\label{alg:decode}
\begin{algorithmic}[1]
\Require $\mathbf{X}\in[0,1]^{2\times T}$, budget $Q$, limits $K$, $W$, $L$
\State $\mathcal{T}\gets$ up to $K$ slots with the largest $X_{1t}>0$; $\sigma\gets\sum_{t\in\mathcal{T}}X_{1t}$
\State $q_t\gets Q\,X_{1t}\min(1,1/\sigma)$ for $t\in\mathcal{T}$, $q_t\gets0$ otherwise
\State $\mathcal{R}\gets$ maximal runs of slots with $X_{2t}>0.5$; keep up to $W$ runs with the largest $\sum X_{2t}$
\State $w_t\gets\mathbb{I}[t\text{ in a kept run}]$
\While{$\sum_t w_t>L$}
\State set $w_u\gets0$ for the run end $u$ with the smallest $X_{2u}$
\EndWhile
\State \Return $(\mathbf{q},\mathbf{w})$
\end{algorithmic}
\end{algorithm}

\subsection{Leverage Map and Initialization}
Before the search, MEIS evaluates each single action alone: a debunk of size $Q/K$ in slot $t$ and a throttling window of length $L/W$ starting in slot $t$. The reductions they achieve, $\ell^D_t$ and $\ell^T_t$, form a leverage map of $2T$ evaluations. It shows when each kind of action pays and is the empirical counterpart of the ``optimal moment'': a slot that ranks high on $\ell^T$ is one in which throttling removes many future messages, and a debunk with negative leverage backfires. A quarter of the initial population places the debunks on the top slots of $\ell^D$ and a throttling window on a slot drawn with probability proportional to $\max(\ell^T_t,0)$; the rest is random schedules that satisfy the constraints.

\subsection{Matrix Variation}
In each generation, every schedule $\mathbf{X}_i$ produces one trial. A matrix mutant
\begin{equation}
\mathbf{V}_i=\mathbf{X}_i+\mathbf{F}_1\odot(\mathbf{X}_{\mathrm{best}}-\mathbf{X}_i)+\mathbf{F}_2\odot(\mathbf{X}_{r_1}-\mathbf{X}_{r_2})
\end{equation}
uses one random scale factor per row ($\mathbf{F}_1,\mathbf{F}_2\in[0.3,0.9]^{2\times1}$ broadcast along time), so that debunk and throttle rows move at their own rates. Time-block crossover then copies whole blocks of $b$ consecutive slots, with $b$ drawn from $\{1,3,6,12\}$, from $\mathbf{V}_i$ into a copy of $\mathbf{X}_i$, each block and row with a probability drawn from $[0.3,0.9]$, so that neighbouring slots tend to move together. With probability $0.5$, one structure-aware move follows: move a debunk post to a slot drawn from the debunk leverage or to a neighbouring slot; split a post or merge it with a neighbour; shift a throttling window by up to three slots; or extend or shorten a window by one slot, or move it to a slot drawn from the throttle leverage. Every entry of the trial is then clipped to $[0,1]$, and the trial replaces $\mathbf{X}_i$ if it is not worse. Every evaluation is charged to the budget: the $2T$ of the leverage map, the $N_p=40$ of the initial population and every trial; when fewer evaluations remain than there are trials, only that many trials are evaluated and the rest are discarded, so a run uses exactly its budget. The supplementary material, Section~S3, gives the remaining details.

%% file: sec_data.tex
\section{Data and Experimental Design}\label{sec:data}

\subsection{Data}
The released CED dataset~\cite{song2021ced} contains \VnRumor{} rumors, taken from Weibo's platform for reporting false information, and \VnNonrumor{} non-rumors, each with its original post and the timestamped reposts and comments it received; the posts date from 2010 to 2014. Within seven days of posting there are \VmsgRumor{} messages on rumors and \VmsgNonrumor{} on non-rumors. We linked \VnLinked{} rumors (\VlinkedPct\%) to their reports on the same platform, released with~\cite{liu2015statistical}; the median report came \VrepMedH~h after posting, and in the median \VafterRepPct\% of a reported rumor's messages came after its report, so the report time is a natural intervention point. Rumor cascades were split at random into a training set (\VnTrain{} cascades) and a test set (\VnTest); models are fitted on the training set and compared on the test set, and the control experiments use test cascades only and read nothing after the decision time. As a second dataset we use CHECKED~\cite{yang2021checked}: \VchFalse{} COVID-19 posts judged false by Weibo's experts and \VchOfficial{} posts of an official news account, from 2019--2020.

\subsection{Doubting and Spreading Messages}\label{sec:doubt}
A message is labelled as doubting if it contains a cue of doubt or refutation (for example \zh{谣言} ``rumor'', \zh{辟谣} ``debunked'', \zh{假的} ``fake'', \zh{求证} ``seeking verification'') and no negation of such a cue. Three human annotators checked the label on a stratified sample of \VannNlab{} labelled and \VannNunlabS{} unlabelled rumor messages (Cohen's $\kappa=\VannKappa$ between the two independent judges): \VannPrec\% of the labelled messages did express doubt about or refute the post, and the label finds about \VannRec\% of the doubting messages, so it is precise but incomplete (supplementary material, Section~S1). Doubting messages make up \VdoubtRumorPct\% of the messages on rumors. The \emph{spreading} stream $S$ is everything the lexicon does not label: reposts without text, ordinary comments and the doubting messages the lexicon misses; it counts interactions that keep a post in circulation, not endorsements, and neither stream measures belief. Section~\ref{sec:res-robust} re-fits the model with labels perturbed at the measured error rates.

\subsection{Scenarios and Compared Methods}\label{sec:setup}
In scenario~B1 the platform decides one hour after the rumor is posted; in scenario~A it decides when the rumor is reported. We sampled at random \VnBone{} test cascades for B1 and \VnA{} for A among those for which the model expects at least 20 spreading messages in the next 72~h. Unless stated otherwise, the debunk budget $Q$ is 10\% of the expected spreading without intervention, at most $K=3$ debunk posts and $W=2$ throttling windows of $L=12$~h in total are allowed, and throttling multiplies spreading by $e^{-0.25}$.

Every method returns a $2\times T$ matrix decoded by Algorithm~\ref{alg:decode}, so all search the same space and are charged for every evaluation of \eqref{eq:obj}. Three kinds of reference bracket MEIS. \emph{Rules} fix the schedule by a simple policy (ASAP, Spread, Peak, PrimeTime, Leverage). \emph{Structured search} exploits the problem's structure: structured greedy (SG) chooses the best throttling window by enumeration, then a second, then the debunk posts one by one; exhaustive throttling (ET) enumerates every admissible pair of windows, which is the exact optimum of the throttling subproblem, and ETG adds debunks greedily and re-enumerates until no improvement, at \VetgEvalMinBone--\VetgEvalMaxBone{} evaluations per cascade. ETG is a strong heuristic for the joint problem, not its global optimum. \emph{General-purpose optimizers} with the same budget of 5000 evaluations as MEIS are CMA-ES~\cite{hansen2001completely}, DE/rand/1/bin~\cite{storn1997differential}, a real-coded GA, PSO, random search and SPSA, with commonly used parameter settings and no tuning to this problem (supplementary material, Section~S3); the ablation of Section~\ref{sec:res-ctl} measures how much of MEIS's advantage over DE comes from its structured start rather than its operators. Two further settings, $W=3$ windows of $L=18$~h and $W=4$ windows of $L=24$~h, test the scheduler where enumeration is costly (about 12~min and 24~h per cascade), and DE and CMA-ES are also run from MEIS's leverage-guided start, its $2T$ evaluations charged to their budget. The decision-time sweep of Section~\ref{sec:res-lessons} uses a separate random sample of \VnSweep{} eligible test cascades. Each stochastic method was run with three seeds on every cascade. We report the reduction $1-F/F_0$ of the proxy spreading in the 72-h horizon relative to no intervention, averaged over runs and cascades, and compare MEIS with each method by two-sided Wilcoxon signed-rank tests~\cite{wilcoxon1945individual} over cascades with Holm's correction, with 95\% bootstrap intervals of the mean difference. Everything is implemented in C with the standard library only; a forward run of the model takes about \VsimUs~$\mu$s on one core, and a run of MEIS with 5000 evaluations \VsecMeis~s.

%% file: sec_results.tex
\section{Results}\label{sec:results}

\subsection{Empirical Support for the Decomposition}\label{sec:res-model}
\begin{figure*}[t]
\centering
\input{figs/rhythm}
\caption{The daily rhythm. (a) Fitted rhythm $\rho(h)$ for rumor cascades with one and four harmonics in its logarithm (merged stream) and in the SHD. (b) Periodogram of the logarithm of hourly reposts and comments on official COVID-19 posts (CHECKED, 2020); dotted lines mark the harmonics of one day.}
\label{fig:rhythm}
\end{figure*}
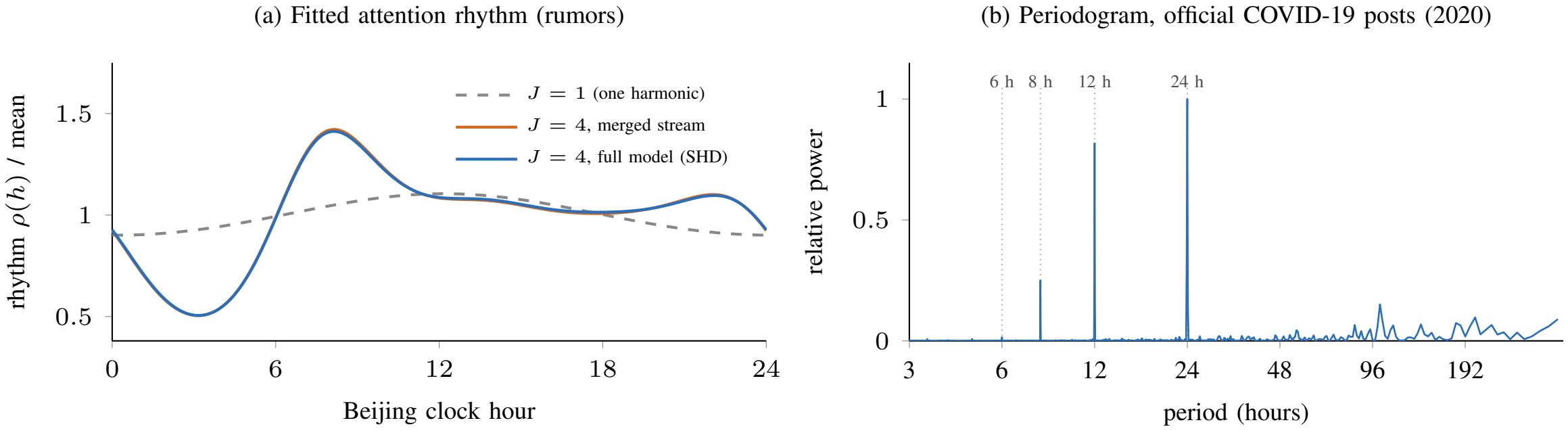

\input{tab_models}
Table~\ref{tab:models} compares model variants by the log-likelihood of the test cascades. Each element of the decomposition earns its place. Multi-scale propagation waves are essential: a single exponential kernel loses \VlossHone{} log-likelihood units. The log-rhythm needs several harmonics: in an internal ablation a single harmonic recovers only \VpctJoneOfFour\% of what four harmonics recover, and the fitted rhythm (Fig.~\ref{fig:rhythm}a) bottoms out at \VrhyMin{} times its mean at \VrhyMinAt{} Beijing time, peaks at \VrhyMax{} times at \VrhyMaxAt{} and has a second rise at \VrhySecondAt. The first three harmonics also dominate the raw periodogram of hourly activity on official COVID-19 posts (Fig.~\ref{fig:rhythm}b), which also reflects when posts appear. Splitting the messages into spreading and doubting streams, letting visible doubt suppress spreading and letting triggered waves age improve the fit further; this model is the SHD used for control.

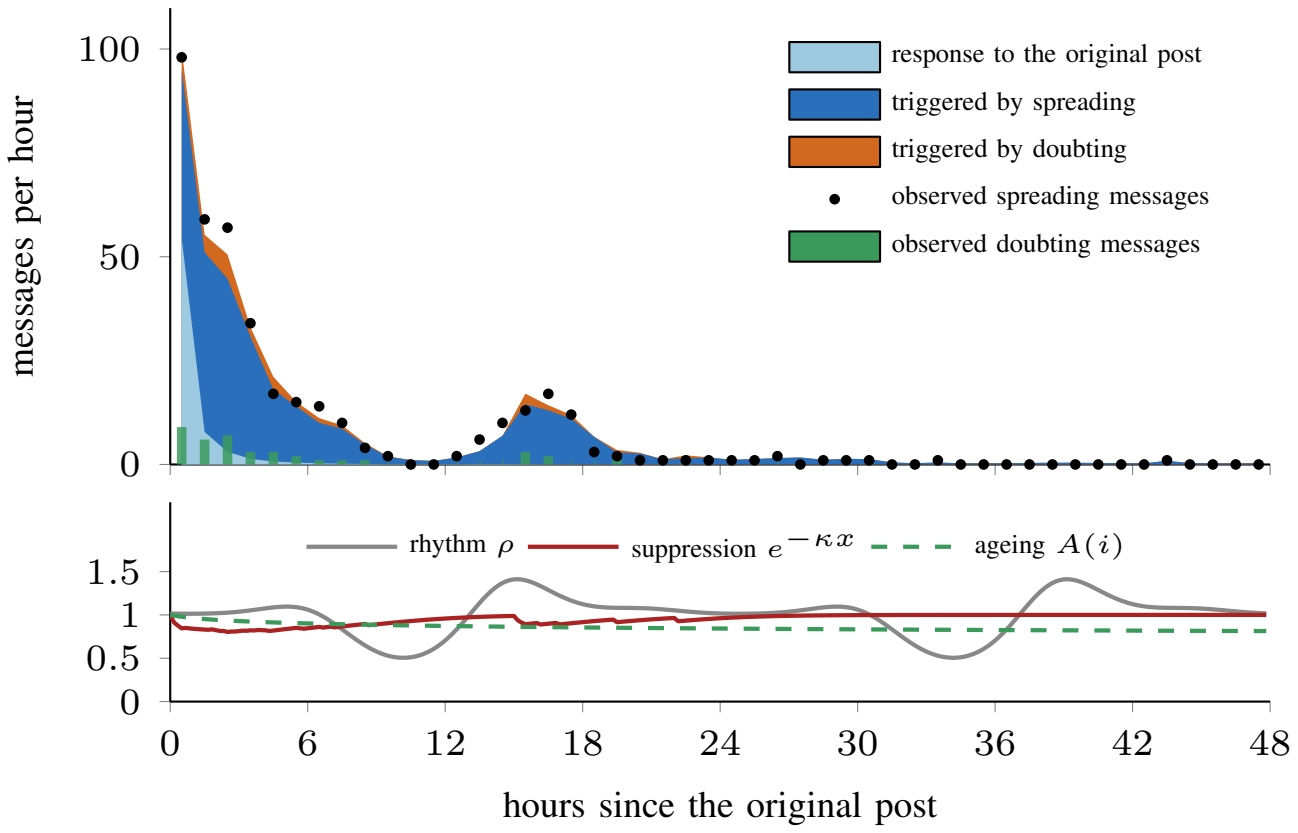
\begin{figure}[t]
\centering
\input{figs/decomposition}
\caption{Decomposition of a held-out rumor cascade. Top: hourly components of the fitted spreading intensity and the observed messages. Bottom: the rhythm, the suppression by visible doubt and the ageing of triggered waves.}
\label{fig:decomp}
\end{figure}

The fitted SHD gives a quantitative picture of a Weibo rumor (Fig.~\ref{fig:decomp}, Table~\ref{tab:effects}). The response to the original post is fast, with \VepsTen\% of its weight on a 10-minute scale; the baseline gain of spreading on spreading (before rhythm, ageing and suppression) is \VbrSS, \VpctSSinHour\% of it within an hour, and triggering weakens by \VageDay\% after a day. Doubt is double-edged in the fitted model. Visible doubt suppresses spreading: five recent doubting messages lower the spreading intensity by \VsuppFive\% and twenty by \VsuppTwenty\%. At the same time, the baseline gains of doubting messages are \VbrSD{} on spreading, all on the 20-minute scale, and \VbrDD{} on doubting. The dataset does not record whether a message is a repost or a comment, so this cross-excitation is an association; re-exposure by doubting reposts is the leading hypothesis, and unobserved shocks that drive both streams are an alternative. In the frequency domain all kernels are low-pass filters (supplementary material, Fig.~S1), and the doubting-to-spreading kernel acts fastest. Cluster-robust confidence intervals with cascades as clusters (Table~\ref{tab:effects}) keep cross-excitation, suppression and ageing clearly away from zero.

\input{tab_effects}

One thing the data cannot tell is how strongly the platform's own handling throttles a rumor. Spreading is \VpctStep\% lower after a rumor is reported, and the drop starts at the report, not before; but pseudo-reports placed on \VnPlacebo{} non-rumors at the same stage of their activity show a drop of almost the same size ($\gamma=\VgammaPlacebo$, 95\% interval \VgammaPlaceboLo--\VgammaPlaceboHi, against \VgammaStep{} on rumors), because users report rumors near their peak (supplementary material, Section~S2). The throttling strength is therefore an assumption in what follows, set to $e^{-0.25}$ and varied.

\subsection{MEIS Solves the Scheduling Problem Efficiently}\label{sec:res-ctl}
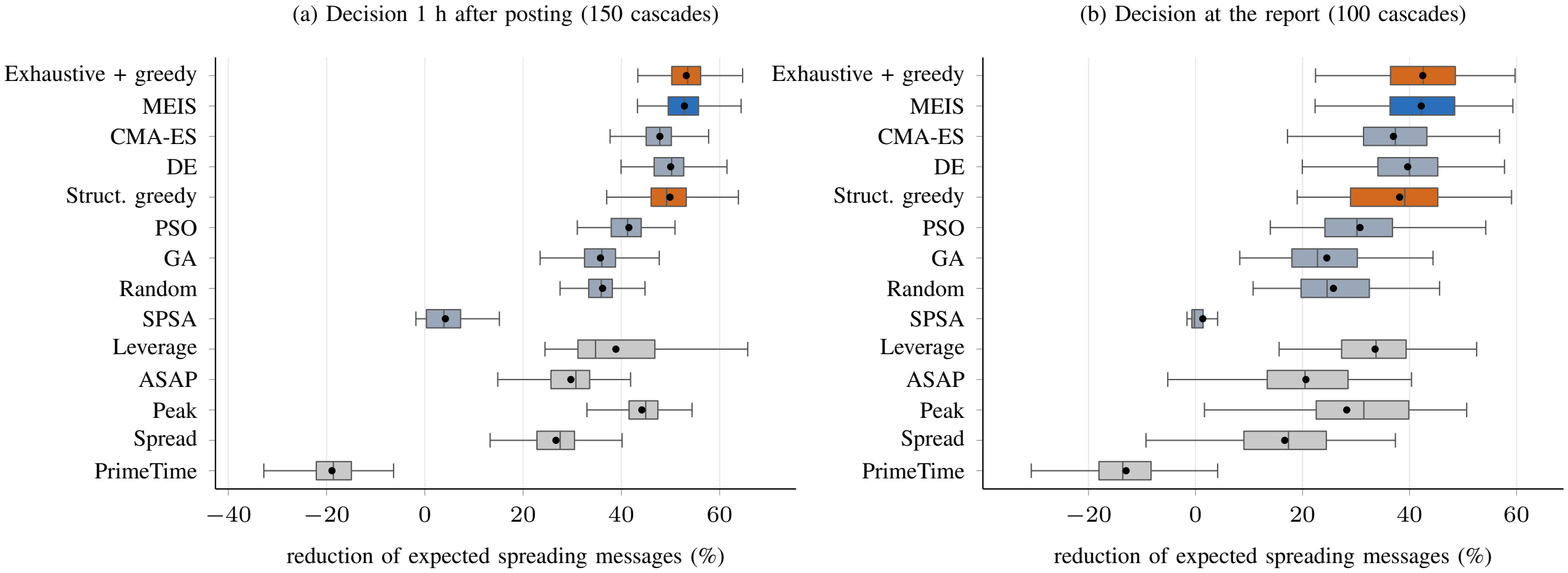
\begin{figure*}[t]
\centering
\input{figs/ctl_box}
\caption{Reduction of the proxy spreading in the next 72~h, per cascade (boxes: quartiles; whiskers: 1.5 interquartile ranges, outliers not drawn; dots: means). Blue: MEIS; orange: exhaustive throttling + greedy debunks and structured greedy; grey: general optimizers; light grey: rules.}
\label{fig:ctlbox}
\end{figure*}

\input{tab_ctl}
Table~\ref{tab:ctl} and Fig.~\ref{fig:ctlbox} compare the schedulers. The exhaustive search sets the reference: enumerating every admissible pair of throttling windows with no debunks (ET) reduces the proxy spreading by \VEtBone\% on average in B1, and adding debunks greedily (ETG) reaches \VEtgBone\%, at \VetgEvalMinBone--\VetgEvalMaxBone{} evaluations per cascade. With 5000 evaluations, MEIS reached \VMeisBone\%, \VEtgGapBone{} points \VEtgSideBone{} ETG (better on \VEtgWBone{} cascades, worse on \VEtgLBone, with no ties); the exhaustive throttling optimum alone (ET) is also ahead of MEIS on most cascades, so MEIS usually stops at a near-optimal rather than the optimal pair of windows. Structured greedy, which commits to the best single window first, reached \VSgBone\%; the general-purpose optimizers with the same budget were behind MEIS, DE at \VDeBone\% and CMA-ES at \VCmaBone\%, with PSO, random search and the GA further behind and SPSA nearly ineffective; and the best rule reached \VPeakBone\%, while debunking at prime time made spreading worse ($\VPrimeBone\%$). Against each general-purpose optimizer MEIS found the better schedule on at least \VwinMinBone{} of the \VnBone{} cascades (Holm-corrected $p<\VholmBone$). The picture is the same when the platform decides at the time of the report (scenario A, a median of \VrepMedA~h after posting among its \VnA{} cascades): less of the remaining spread can be prevented, ETG reaching \VEtgA\%, ET \VEtA\% (ahead of MEIS on \VEtLA{} of the \VnA{} cascades) and MEIS \VMeisA\%, ahead of DE (\VDeA\%), SG (\VSgA\%) and CMA-ES (\VCmaA\%).

MEIS is also the fastest optimizer to converge: after 1000 evaluations it had reached \VconvMeisThousand\% on average, more than any other optimizer reached with 5000 (supplementary material, Fig.~S2). With ten times the budget it reached \VablMeisTenK\%, closer to ETG but still short of it. The claim for MEIS is one of efficiency, not of optimality.

\emph{Which parts of MEIS matter.} MEIS and DE differ in more than the matrix form, so Table~\ref{tab:abl} adds the elements of MEIS to DE one at a time. The search direction alone does not help: moving towards the current best changes the reduction by $\VLadCtbGain$ points, because the population collapses early, and the row-wise scale factors by $\VLadRowGain$. Added in this order, the elements that respect the structure of a schedule recover the loss and more: time-block crossover adds \VLadBlockGain{} points, the structured start \VLadStartGain, and the leverage map with the structure-aware moves \VLadMeisGain{} points ($p<\VLadMeisPv$).
\input{tab_abl}

\emph{The start, and settings where enumeration is costly.} Given MEIS's leverage-guided start, DE reaches \VinitDeSTwo\%, within \VinitGapDeSTwo{} points of MEIS, whereas a structured random start changes little and CMA-ES profits from neither (supplementary material, Table~S2), most of its Gaussian samples decoding to the full debunk budget. Most of MEIS's lead over DE is therefore the leverage-guided start, which any population method can adopt; its operators add a small but consistent edge. With $W=3$ windows of $L=18$~h and $W=4$ of $L=24$~h, where enumeration would take about 12~min and 24~h per cascade, MEIS reached \VsWThreeMeis\% and \VsWFourMeis\%, ahead of structured greedy (\VsWThreeSg\% and \VsWFourSg\%) and of every general-purpose optimizer with its default start on all \VsWThreeN{} cascades, by \VsWThreeLeadBest{} and \VsWFourLeadBest{} points over the best of them; DE with the leverage-guided start matches it (\VsWThreeDeS\%, \VsWThreeWDeS{} wins each) and trails it by \VsWFourLeadDeS{} points with four windows (\VsWFourDeS\%; Table~S1).

\subsection{What the Schedules Teach}\label{sec:res-lessons}
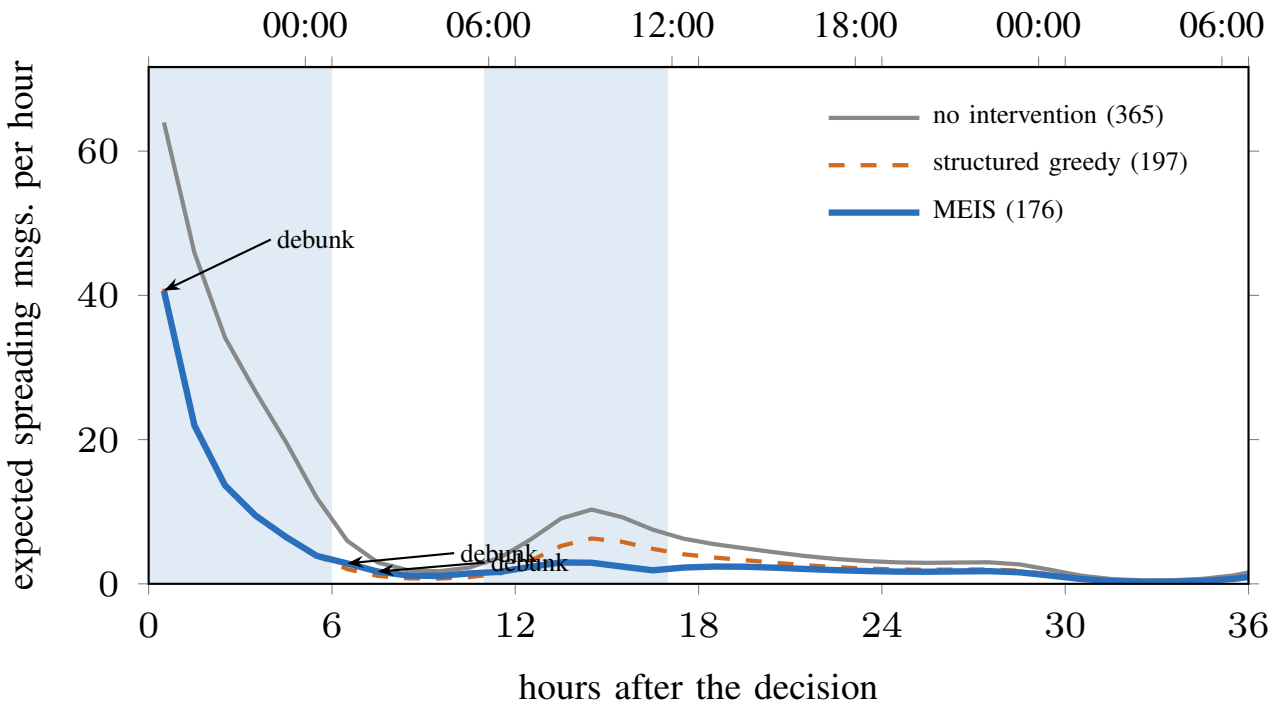
\begin{figure}[t]
\centering
\input{figs/schedule}
\caption{Expected spreading messages per hour for a held-out rumor (decision at \VschedClock{} Beijing time, one hour after posting) without intervention, with the structured greedy schedule and with the MEIS schedule (totals over 72~h in brackets). Shading: MEIS throttling windows; the top axis gives the clock time.}
\label{fig:sched}
\end{figure}

The schedules found by MEIS are simple to describe (Fig.~\ref{fig:sched}), and three lessons follow from them, under the fitted model.

\begin{figure*}[t]
\centering
\input{figs/timing}
\caption{Timing. (a) Reduction achieved by a single action as a function of its start, deciding one hour after posting (medians and quartiles over a separate sample of \VnSweep{} cascades). (b) Median reduction of the remaining spread when the decision is made at 1--24~h after posting.}
\label{fig:timing}
\end{figure*}
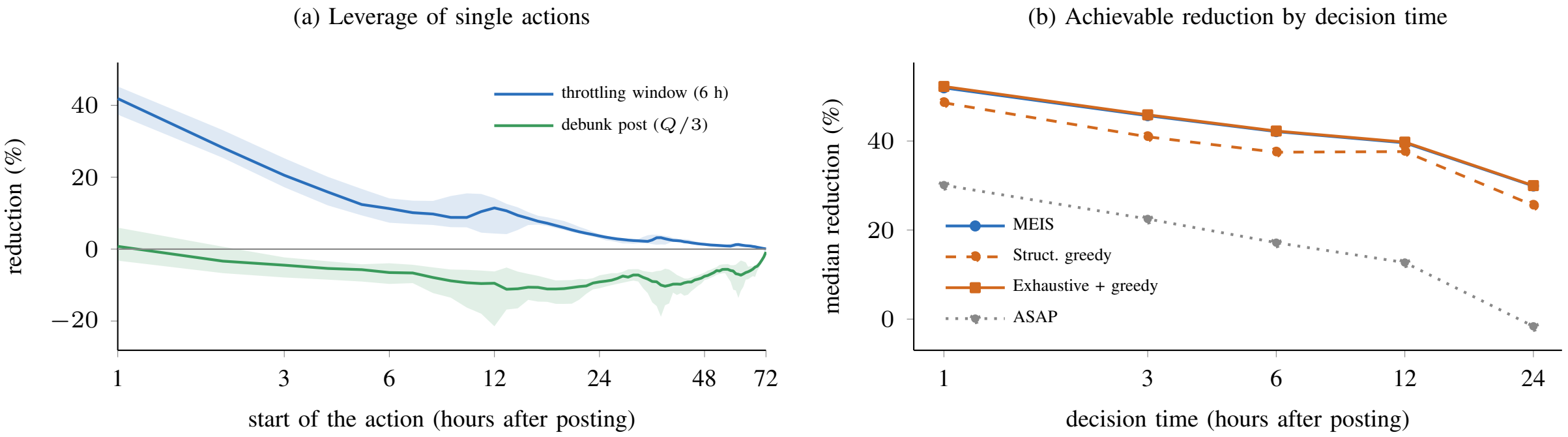

\emph{Act at once.} The leverage map (Fig.~\ref{fig:timing}a) measures the value of a single action over time: deciding one hour after posting, a 6-h throttling window started at once removes \VlevTzero\% of the expected spreading messages in the median cascade, started 2~h later \VlevTtwo\%, and 6~h later \VlevTsix\%. Deciding later costs more than any optimizer can recover (Fig.~\ref{fig:timing}b): the number of spreading messages MEIS prevents falls to \VprevSix\% of its 1-h value when deciding at 6~h and to \VprevTwentyFour\% at 24~h. Qualitatively, this matches the finding that late corrections achieve little~\cite{slaughter2025community}.

\emph{Follow the rhythm.} In \VtwoWinBone{} of the \VnBone{} B1 cascades MEIS splits the throttling budget into two windows: the first starts at once and ends in the evening or at night, and the second starts in \VsecondMorning{} of these cases between 03:00 and 09:00 Beijing time, ahead of the morning peak of attention. Throttling during the night trough yields little because few users are active. A single 12-h window starting at once, which structured greedy chose in all \VsgOneWindow{} cascades because it is the best single action, achieves \VthrOnly\%; MEIS's two windows add \VsplitGain{} points and its debunks \VdebGain, and the exhaustive two-window optimum (ET, \VEtBone\%) confirms that the split is where the gain lies.

\emph{Debunk sparingly and early.} MEIS spent a median of \VdebTotMed\% of the debunk budget, in posts that are mostly tiny, and a debunk helps marginally at best, and only when posted at once. Larger or later debunks backfire in the fitted model: spent in full, ASAP's three debunk posts alone increase spreading by \VasapDebOnly\%, because in this simulation the excitation through recruited doubting messages (baseline gains \VbrDD{} on doubting and \VbrSD{} on spreading) outweighs the suppression by visible doubt over the 72-h horizon. If debunks suppress spreading without recruiting doubting reposts, as a label or a pinned reply would, debunking pays and MEIS spends the whole budget (Section~\ref{sec:res-robust}).

\subsection{What Survives When the Model Is Wrong}\label{sec:res-robust}
The schedules were optimized on a mean-field proxy of a model estimated from observational data with noisy labels. Four checks (supplementary material, Section~S4) ask which conclusions depend on that. (i)~\emph{The proxy.} On 200 stochastic realizations per B1 cascade, the proxy of the uncontrolled spread differed from the simulated mean by \VpxBiasMedMain\% in the median, the ordering of MEIS and SG agreed with that under the simulated means on \VpxAgreeSgMain{} of the \VpxAgreeSgNMain{} cascades on which they differ, and MEIS and ETG stayed as close (\VpxMeisMcMain\% and \VpxEtgMcMain\%). (ii)~\emph{Parameter uncertainty.} Under \VpuDraws{} draws from the sampling distribution of the SHD, MEIS was at least as good as SG on \VpuShare\% of the cascade--draw pairs. (iii)~\emph{Label errors.} With labels perturbed at the measured error rates and the model re-fitted, MEIS reduced spreading by \VrlMeis\% (ETG \VrlEtg\%, SG \VrlSg\%). (iv)~\emph{Outside the model family.} Under cascade-specific parameters, negative-binomial counts, exogenous bursts and all three together (Table~S4), MEIS, ETG, DE and CMA-ES all stay ahead of structured greedy and the rules, whereas the fine order among the best optimizers does not hold: with heterogeneous parameters CMA-ES (\VmsHetCMAES\%) edges ahead of MEIS (\VmsHetMEIS\%). What survives is the ranking of search over whole schedules above structured greedy and rule-based ones. Of the three lessons, the first two follow from the rhythm and the ageing that every generator keeps, whereas the third depends on whether debunks recruit doubting reposts and reverses when they do not. The throttling strength and budget scale the attainable reduction but not the ranking. On the CHECKED false COVID-19 posts, where visible doubt barely suppressed spreading, ETG reached \VsChkEtg\% and MEIS \VsChkMeis\%, ahead of DE and structured greedy and level with CMA-ES in the mean (\VsChkCma\%).

%% file: tab_models.tex
\begin{table}[t]
\centering
\caption{Model Variants on Weibo Rumor Cascades: Log-Likelihood (LL) of Total Message Counts (Training: \VnTrain{} Cascades; Test: \VnTest{})}
\label{tab:models}
\setlength{\tabcolsep}{2.5pt}
\begin{tabular}{lrrrr}
\hline
Model & Shared & Train & Test & $\Delta$ test vs.\\
 & params & LL & LL & multi-scale \\
\hline
One kernel and one wave, merged & 1 & -408906 & -171202 & -30270 \\
Multi-scale kernels & 7 & -336658 & -140932 & +0 \\
\quad + rhythm, $J=1$ & 9 & -335961 & -140699 & +233 \\
\quad + rhythm, $J=2$ & 11 & -334246 & -139865 & +1067 \\
\quad + rhythm, $J=3$ & 13 & -333215 & -139552 & +1380 \\
\quad + rhythm, $J=4$ & 15 & -333121 & -139477 & +1455 \\
\quad + rhythm, $J=6$ & 19 & -332943 & -139445 & +1488 \\
\quad + rhythm ($J=4$) and ageing & 16 & -333064 & -139425 & +1507 \\
\hline
Two streams ($S$, $D$), $J=4$ & 28 & -333109 & -139427 & +1505 \\
\quad + suppression by doubt share & 29 & -333143 & -139443 & +1490 \\
\quad + suppression by doubt count & 29 & -332970 & -139366 & +1566 \\
\quad + ageing (SHD; for control) & 30 & -332811 & -139240 & +1692 \\
\quad + step at the report & 31 & -331308 & -138797 & +2135 \\
\hline
\end{tabular}

\vspace{2pt}
\parbox{\columnwidth}{\footnotesize The first row has one triggering kernel (2~h) and one exogenous wave (1~h). Two-stream models are fitted to both streams, so a two-stream model can fit both streams better and the total counts slightly worse than a simpler one (suppression by doubt share). Each cascade also has its own exogenous scale $\mu_c$. Total counts $n^S+n^D$ make merged and two-stream models comparable. The step at the report uses report times known only in hindsight and is not used for control.}
\end{table}

%% file: figs/rhythm.tex
\begin{tikzpicture}
\begin{groupplot}[shd, group style={group size=2 by 1, horizontal sep=1.4cm}, width=0.44\textwidth, height=4.3cm]
\nextgroupplot[xmin=0, xmax=24, ymax=1.75, xtick={0,6,12,18,24}, xlabel={Beijing clock hour}, ylabel={rhythm $\rho(h)$ / mean}, title={(a) Fitted attention rhythm (rumors)}, legend pos=north east, legend cell align=left]
\addplot[cGrey, dashed, thick] table[x=h, y=J1] {figs/data/rhythm_a.dat};
\addlegendentry{$J=1$ (one harmonic)}
\addplot[cOrange, thick] table[x=h, y=J4] {figs/data/rhythm_a.dat};
\addlegendentry{$J=4$, merged stream}
\addplot[cOurs, thick] table[x=h, y=shd] {figs/data/rhythm_a.dat};
\addlegendentry{$J=4$, full model (SHD)}
\nextgroupplot[xmode=log, xmin=3, xmax=400, ymin=0, ymax=1.15, xtick={3,6,12,24,48,96,192}, xticklabels={3,6,12,24,48,96,192}, xlabel={period (hours)}, ylabel={relative power}, title={(b) Periodogram, official COVID-19 posts (2020)}]
\draw[cGrey!60, densely dotted] (axis cs:24,0) -- (axis cs:24,1.05);\node[font=\tiny, text=black!70, above, inner sep=1pt] at (axis cs:24,1.03) {24~h};
\draw[cGrey!60, densely dotted] (axis cs:12,0) -- (axis cs:12,1.05);\node[font=\tiny, text=black!70, above, inner sep=1pt] at (axis cs:12,1.03) {12~h};
\draw[cGrey!60, densely dotted] (axis cs:8,0) -- (axis cs:8,1.05);\node[font=\tiny, text=black!70, above, inner sep=1pt] at (axis cs:8,1.03) {8~h};
\draw[cGrey!60, densely dotted] (axis cs:6,0) -- (axis cs:6,1.05);\node[font=\tiny, text=black!70, above, inner sep=1pt] at (axis cs:6,1.03) {6~h};
\addplot[cOurs, line width=0.5pt] table[x=period, y=power] {figs/data/rhythm_b.dat};
\end{groupplot}
\end{tikzpicture}

%% file: figs/decomposition.tex
\begin{tikzpicture}
\begin{groupplot}[shd, group style={group size=1 by 2, vertical sep=0.25cm, x descriptions at=edge bottom}, width=\columnwidth, xmin=0, xmax=48, xtick={0,6,12,18,24,30,36,42,48}]
\nextgroupplot[height=4.6cm, ymin=0, ylabel={messages per hour}, legend pos=north east, legend cell align=left]
\addplot[fill=cOrange, draw=none, forget plot] table[x=h, y=all] {figs/data/decomp_top.dat} \closedcycle;
\addplot[fill=cOurs, draw=none, forget plot] table[x=h, y=exoS] {figs/data/decomp_top.dat} \closedcycle;
\addplot[fill=cLight, draw=none, forget plot] table[x=h, y=exo] {figs/data/decomp_top.dat} \closedcycle;
\addlegendimage{area legend, fill=cLight, draw=none}\addlegendentry{response to the original post}
\addlegendimage{area legend, fill=cOurs, draw=none}\addlegendentry{triggered by spreading}
\addlegendimage{area legend, fill=cOrange, draw=none}\addlegendentry{triggered by doubting}
\addplot[only marks, mark=*, mark size=0.8pt, black] table[x=h, y=obsS] {figs/data/decomp_top.dat};\addlegendentry{observed spreading messages}
\addplot[ycomb, cGreen, line width=1.8pt, opacity=0.85, forget plot] table[x=h, y=obsD] {figs/data/decomp_top.dat};\addlegendimage{area legend, fill=cGreen, draw=none}\addlegendentry{observed doubting messages}
\nextgroupplot[height=2.9cm, ymin=0, ymax=2.3, ytick={0,0.5,1,1.5}, xlabel={hours since the original post}, legend style={at={(0.5,0.98)}, anchor=north}, legend columns=3]
\addplot[cGrey, thick] table[x=t, y=rho] {figs/data/decomp_bottom.dat};\addlegendentry{rhythm $\rho$}
\addplot[cRed, thick] table[x=t, y=g] {figs/data/decomp_bottom.dat};\addlegendentry{suppression $e^{-\kappa x}$}
\addplot[cGreen, thick, dashed] table[x=t, y=age] {figs/data/decomp_bottom.dat};\addlegendentry{ageing $A(i)$}
\end{groupplot}
\end{tikzpicture}

%% file: tab_effects.tex
\begin{table}[t]
\centering
\caption{Estimated Effects in the SHD and, for the Report Step, in the SHD With That Step (Training Cascades, 95\% Cluster-Robust Confidence Intervals)}
\label{tab:effects}
\setlength{\tabcolsep}{1.2pt}
\begin{tabular}{lll}
\hline
Effect & Estimate (95\% CI) & Meaning \\
\hline
Cross-excitation $a^{SD}_1$ & 0.88 (0.72--1.04) & baseline gain per doubting msg. \\
Suppression $\kappa$ & 0.083 (0.064--0.103) & 20 recent doubts $-22\%$ (18--27) \\
Ageing $\eta$ & 0.053 (0.033--0.073) & triggering $-\VageDay\%$ after 24~h \\
Doubting share $\zeta$ & 0.028 (0.024--0.032) & of direct responses \\
\hline
Step at report $\gamma$ & 0.234 (0.206--0.262) & rumors, test only: $-21\%$ \\
\quad placebo & 0.208 (0.184--0.232) & non-rumors, placebo: $-19\%$ \\
\hline
\end{tabular}
\end{table}

%% file: tab_ctl.tex
\begin{table*}[t]
\centering
\caption{Reduction of Expected Spreading Messages (\%, Mean Over Cascades), Mean Rank, Wins/Losses of MEIS and Holm-Corrected $p$ (Wilcoxon) Against MEIS}
\label{tab:ctl}
\setlength{\tabcolsep}{4pt}
\begin{tabular}{lrrrrrrrr}
\hline
& \multicolumn{4}{c}{B1: 1 h after posting (150)} & \multicolumn{4}{c}{A: at the report (100)} \\
Method & Red. & Rank & W/L & $p$ & Red. & Rank & W/L & $p$ \\
\hline
MEIS (ours) & 52.8 & 2.63 & -- & -- & 42.2 & 2.77 & -- & -- \\
Exhaustive throttling + greedy debunks & 53.2 & 1.24 & 2/148 & $<10^{-24}$ & 42.5 & 1.37 & 0/100 & $<10^{-16}$ \\
Exhaustive throttling only & 52.5 & 2.33 & 59/91 & 0.279 & 42.2 & 1.96 & 23/77 & 0.006 \\
Structured greedy & 49.9 & 4.73 & 148/2 & $<10^{-24}$ & 38.1 & 5.11 & 100/0 & $<10^{-16}$ \\
\hline
CMA-ES & 47.8 & 6.12 & 150/0 & $<10^{-24}$ & 37.0 & 6.29 & 100/0 & $<10^{-16}$ \\
DE & 50.0 & 4.88 & 147/3 & $<10^{-24}$ & 39.7 & 4.56 & 100/0 & $<10^{-16}$ \\
GA & 35.7 & 10.30 & 150/0 & $<10^{-24}$ & 24.5 & 10.70 & 100/0 & $<10^{-16}$ \\
PSO & 41.5 & 8.31 & 150/0 & $<10^{-24}$ & 30.7 & 8.46 & 100/0 & $<10^{-16}$ \\
Random search & 36.2 & 10.09 & 150/0 & $<10^{-24}$ & 25.8 & 10.22 & 100/0 & $<10^{-16}$ \\
SPSA & 4.2 & 13.99 & 150/0 & $<10^{-24}$ & 1.4 & 13.86 & 100/0 & $<10^{-16}$ \\
\hline
ASAP & 29.7 & 11.37 & 150/0 & $<10^{-24}$ & 20.6 & 11.25 & 100/0 & $<10^{-16}$ \\
Spread & 26.7 & 12.75 & 150/0 & $<10^{-24}$ & 16.7 & 12.63 & 100/0 & $<10^{-16}$ \\
Peak & 44.2 & 7.31 & 150/0 & $<10^{-24}$ & 28.3 & 8.71 & 100/0 & $<10^{-16}$ \\
PrimeTime & -18.9 & 15.00 & 150/0 & $<10^{-24}$ & -13.0 & 14.83 & 100/0 & $<10^{-16}$ \\
Leverage & 38.9 & 8.96 & 150/0 & $<10^{-24}$ & 33.6 & 7.29 & 100/0 & $<10^{-16}$ \\
\hline
\end{tabular}
\end{table*}

%% file: figs/ctl_box.tex
\begin{tikzpicture}
\begin{groupplot}[shd, group style={group size=2 by 1, horizontal sep=2.0cm}, width=0.43\textwidth, height=6.2cm, xmajorgrids, grid style={black!8}]
\nextgroupplot[title={(a) Decision 1 h after posting (150 cascades)}, xlabel={reduction of expected spreading messages (\%)}, ytick={1,...,14}, y dir=reverse, ymin=0.4, ymax=14.6, yticklabels={Exhaustive + greedy,MEIS,CMA-ES,DE,Struct.\ greedy,PSO,GA,Random,SPSA,Leverage,ASAP,Peak,Spread,PrimeTime}, boxplot/draw direction=x]
\addplot+[boxplot prepared={lower whisker=43.3465, lower quartile=50.2512, median=53.5012, upper quartile=56.1275, upper whisker=64.6763, draw position=1, box extend=0.6}, fill=cOrange, draw=black!65, solid, mark=none, line width=0.4pt] coordinates {};
\addplot+[boxplot prepared={lower whisker=43.2746, lower quartile=49.5359, median=52.7709, upper quartile=55.6916, upper whisker=64.3653, draw position=2, box extend=0.6}, fill=cOurs, draw=black!65, solid, mark=none, line width=0.4pt] coordinates {};
\addplot+[boxplot prepared={lower whisker=37.7051, lower quartile=45.0413, median=47.8247, upper quartile=50.1636, upper whisker=57.7523, draw position=3, box extend=0.6}, fill=cOpt, draw=black!65, solid, mark=none, line width=0.4pt] coordinates {};
\addplot+[boxplot prepared={lower whisker=39.9372, lower quartile=46.6610, median=50.2302, upper quartile=52.6835, upper whisker=61.4857, draw position=4, box extend=0.6}, fill=cOpt, draw=black!65, solid, mark=none, line width=0.4pt] coordinates {};
\addplot+[boxplot prepared={lower whisker=37.0100, lower quartile=46.0541, median=49.2033, upper quartile=53.2039, upper whisker=63.8139, draw position=5, box extend=0.6}, fill=cOrange, draw=black!65, solid, mark=none, line width=0.4pt] coordinates {};
\addplot+[boxplot prepared={lower whisker=31.0328, lower quartile=37.9304, median=41.2605, upper quartile=44.0283, upper whisker=50.9046, draw position=6, box extend=0.6}, fill=cOpt, draw=black!65, solid, mark=none, line width=0.4pt] coordinates {};
\addplot+[boxplot prepared={lower whisker=23.4677, lower quartile=32.5005, median=36.0198, upper quartile=38.8028, upper whisker=47.7025, draw position=7, box extend=0.6}, fill=cOpt, draw=black!65, solid, mark=none, line width=0.4pt] coordinates {};
\addplot+[boxplot prepared={lower whisker=27.5203, lower quartile=33.3515, median=35.9019, upper quartile=38.1515, upper whisker=44.8100, draw position=8, box extend=0.6}, fill=cOpt, draw=black!65, solid, mark=none, line width=0.4pt] coordinates {};
\addplot+[boxplot prepared={lower whisker=-1.8142, lower quartile=0.3206, median=3.8788, upper quartile=7.2807, upper whisker=15.1716, draw position=9, box extend=0.6}, fill=cOpt, draw=black!65, solid, mark=none, line width=0.4pt] coordinates {};
\addplot+[boxplot prepared={lower whisker=24.4568, lower quartile=31.1504, median=34.7386, upper quartile=46.8090, upper whisker=65.7086, draw position=10, box extend=0.6}, fill=cRule, draw=black!65, solid, mark=none, line width=0.4pt] coordinates {};
\addplot+[boxplot prepared={lower whisker=14.8337, lower quartile=25.6623, median=30.7477, upper quartile=33.5454, upper whisker=41.8701, draw position=11, box extend=0.6}, fill=cRule, draw=black!65, solid, mark=none, line width=0.4pt] coordinates {};
\addplot+[boxplot prepared={lower whisker=32.9917, lower quartile=41.5632, median=44.9561, upper quartile=47.4257, upper whisker=54.3899, draw position=12, box extend=0.6}, fill=cRule, draw=black!65, solid, mark=none, line width=0.4pt] coordinates {};
\addplot+[boxplot prepared={lower whisker=13.2891, lower quartile=22.8123, median=27.5374, upper quartile=30.4544, upper whisker=40.1329, draw position=13, box extend=0.6}, fill=cRule, draw=black!65, solid, mark=none, line width=0.4pt] coordinates {};
\addplot+[boxplot prepared={lower whisker=-32.7619, lower quartile=-22.0893, median=-18.6165, upper quartile=-14.9465, upper whisker=-6.3602, draw position=14, box extend=0.6}, fill=cRule, draw=black!65, solid, mark=none, line width=0.4pt] coordinates {};
\addplot[only marks, mark=*, mark size=0.9pt, black] coordinates {(53.2021,1) (52.8266,2) (47.8313,3) (50.0338,4) (49.8855,5) (41.5234,6) (35.7455,7) (36.1749,8) (4.1797,9) (38.8832,10) (29.7216,11) (44.1658,12) (26.6825,13) (-18.8946,14) };
\nextgroupplot[title={(b) Decision at the report (100 cascades)}, xlabel={reduction of expected spreading messages (\%)}, ytick={1,...,14}, y dir=reverse, ymin=0.4, ymax=14.6, yticklabels={Exhaustive + greedy,MEIS,CMA-ES,DE,Struct.\ greedy,PSO,GA,Random,SPSA,Leverage,ASAP,Peak,Spread,PrimeTime}, boxplot/draw direction=x]
\addplot+[boxplot prepared={lower whisker=22.4253, lower quartile=36.4403, median=42.5428, upper quartile=48.5629, upper whisker=59.7317, draw position=1, box extend=0.6}, fill=cOrange, draw=black!65, solid, mark=none, line width=0.4pt] coordinates {};
\addplot+[boxplot prepared={lower whisker=22.3518, lower quartile=36.3581, median=42.2130, upper quartile=48.4344, upper whisker=59.3064, draw position=2, box extend=0.6}, fill=cOurs, draw=black!65, solid, mark=none, line width=0.4pt] coordinates {};
\addplot+[boxplot prepared={lower whisker=17.1907, lower quartile=31.4051, median=37.3484, upper quartile=43.2426, upper whisker=56.8205, draw position=3, box extend=0.6}, fill=cOpt, draw=black!65, solid, mark=none, line width=0.4pt] coordinates {};
\addplot+[boxplot prepared={lower whisker=19.9618, lower quartile=34.0860, median=39.9919, upper quartile=45.2802, upper whisker=57.7455, draw position=4, box extend=0.6}, fill=cOpt, draw=black!65, solid, mark=none, line width=0.4pt] coordinates {};
\addplot+[boxplot prepared={lower whisker=19.0071, lower quartile=28.9689, median=39.1129, upper quartile=45.2773, upper whisker=59.0577, draw position=5, box extend=0.6}, fill=cOrange, draw=black!65, solid, mark=none, line width=0.4pt] coordinates {};
\addplot+[boxplot prepared={lower whisker=13.9792, lower quartile=24.1796, median=30.1725, upper quartile=36.8073, upper whisker=54.2406, draw position=6, box extend=0.6}, fill=cOpt, draw=black!65, solid, mark=none, line width=0.4pt] coordinates {};
\addplot+[boxplot prepared={lower whisker=8.2657, lower quartile=18.0143, median=22.7987, upper quartile=30.2400, upper whisker=44.3868, draw position=7, box extend=0.6}, fill=cOpt, draw=black!65, solid, mark=none, line width=0.4pt] coordinates {};
\addplot+[boxplot prepared={lower whisker=10.7701, lower quartile=19.7204, median=24.5876, upper quartile=32.4877, upper whisker=45.6158, draw position=8, box extend=0.6}, fill=cOpt, draw=black!65, solid, mark=none, line width=0.4pt] coordinates {};
\addplot+[boxplot prepared={lower whisker=-1.5905, lower quartile=-0.6790, median=-0.1873, upper quartile=1.4203, upper whisker=4.1265, draw position=9, box extend=0.6}, fill=cOpt, draw=black!65, solid, mark=none, line width=0.4pt] coordinates {};
\addplot+[boxplot prepared={lower whisker=15.6279, lower quartile=27.3062, median=33.7391, upper quartile=39.3567, upper whisker=52.5404, draw position=10, box extend=0.6}, fill=cRule, draw=black!65, solid, mark=none, line width=0.4pt] coordinates {};
\addplot+[boxplot prepared={lower whisker=-5.1858, lower quartile=13.4060, median=20.4665, upper quartile=28.5033, upper whisker=40.3655, draw position=11, box extend=0.6}, fill=cRule, draw=black!65, solid, mark=none, line width=0.4pt] coordinates {};
\addplot+[boxplot prepared={lower whisker=1.6705, lower quartile=22.5613, median=31.4637, upper quartile=39.8605, upper whisker=50.6821, draw position=12, box extend=0.6}, fill=cRule, draw=black!65, solid, mark=none, line width=0.4pt] coordinates {};
\addplot+[boxplot prepared={lower whisker=-9.2541, lower quartile=9.0412, median=17.3744, upper quartile=24.4501, upper whisker=37.3561, draw position=13, box extend=0.6}, fill=cRule, draw=black!65, solid, mark=none, line width=0.4pt] coordinates {};
\addplot+[boxplot prepared={lower whisker=-30.6936, lower quartile=-18.0458, median=-13.5934, upper quartile=-8.3056, upper whisker=4.1373, draw position=14, box extend=0.6}, fill=cRule, draw=black!65, solid, mark=none, line width=0.4pt] coordinates {};
\addplot[only marks, mark=*, mark size=0.9pt, black] coordinates {(42.4761,1) (42.1891,2) (36.9844,3) (39.6510,4) (38.1458,5) (30.7389,6) (24.5366,7) (25.7707,8) (1.3603,9) (33.5606,10) (20.6350,11) (28.2612,12) (16.6696,13) (-12.9843,14) };
\end{groupplot}
\end{tikzpicture}

%% file: tab_abl.tex
\begin{table}[t]
\centering
\caption{From DE to MEIS, One Design Element at a Time (\VnAbl{} B1 Cascades, Three Runs Each, 5000 Evaluations): Mean Reduction (\%), Gain Over the Previous Row, Wins/Losses Against the Previous Row and Uncorrected Wilcoxon $p$}
\label{tab:abl}
\setlength{\tabcolsep}{2pt}
\begin{tabular}{lrrrr}
\hline
Variant & Red. & Gain & W/L & $p$ \\
\hline
DE/rand/1/bin, generic start & 50.0 & -- & -- & -- \\
DE/current-to-best/1, generic start & 44.9 & -5.1 & 5/145 & $<10^{-25}$ \\
+ row-wise scale factors & 44.9 & 0.0 & 74/76 & 0.980 \\
+ time-block crossover & 48.0 & +3.1 & 126/24 & $<10^{-18}$ \\
+ structured random start & 51.3 & +3.3 & 134/16 & $<10^{-22}$ \\
+ leverage map, structure moves (MEIS) & 52.8 & +1.5 & 139/11 & $<10^{-22}$ \\
\hline
DE/rand/1/bin, 50\,000 evals. & 51.8 & & & \\
MEIS, 50\,000 evals.\ (vs.\ above) & 53.1 & & 148/2 & $<10^{-24}$ \\
\hline
\end{tabular}
\end{table}

%% file: figs/schedule.tex
\begin{tikzpicture}
\begin{axis}[shd, width=\columnwidth, height=5.0cm, xmin=0, xmax=36, ymin=0, ymax=71.6613, xtick={0,6,12,18,24,30,36}, xlabel={hours after the decision}, ylabel={expected spreading msgs.\ per hour}, legend pos=north east, legend cell align=left, axis lines*=box, axis on top]
\addplot[fill=cOurs!14, draw=none, forget plot] coordinates {(0,0) (0,71.6613) (6,71.6613) (6,0)} \closedcycle;
\addplot[fill=cOurs!14, draw=none, forget plot] coordinates {(11,0) (11,71.6613) (17,71.6613) (17,0)} \closedcycle;
\addplot[cGrey, thick] table[x=h, y=base] {figs/data/schedule.dat};\addlegendentry{no intervention (365)}
\addplot[cOrange, thick, dashed] table[x=h, y=sg] {figs/data/schedule.dat};\addlegendentry{structured greedy (197)}
\addplot[cOurs, very thick] table[x=h, y=meis] {figs/data/schedule.dat};\addlegendentry{MEIS (176)}
\draw[{Stealth[length=3pt]}-, thin] (axis cs:0.5,40.6446) -- (axis cs:4.0,47.7413) node[right, font=\tiny, inner sep=1pt] {debunk};
\draw[{Stealth[length=3pt]}-, thin] (axis cs:6.5,2.8319) -- (axis cs:10.0,4.2567) node[right, font=\tiny, inner sep=1pt] {debunk};
\draw[{Stealth[length=3pt]}-, thin] (axis cs:7.5,1.6975) -- (axis cs:11.0,2.9521) node[right, font=\tiny, inner sep=1pt] {debunk};
\end{axis}
\begin{axis}[shd, width=\columnwidth, height=5.0cm, xmin=0, xmax=36, axis x line*=top, axis y line=none, ymin=0, ymax=1, xtick={5.1294,11.1294,17.1294,23.1294,29.1294,35.1294}, xticklabels={00:00,06:00,12:00,18:00,00:00,06:00}]
\addplot[draw=none] coordinates {(0,0)};
\end{axis}
\end{tikzpicture}

%% file: figs/timing.tex
\begin{tikzpicture}
\begin{groupplot}[shd, group style={group size=2 by 1, horizontal sep=1.5cm}, width=0.45\textwidth, height=4.5cm]
\nextgroupplot[xmode=log, xmin=1, xmax=72, xtick={1,3,6,12,24,48,72}, xticklabels={1,3,6,12,24,48,72}, xlabel={start of the action (hours after posting)}, ylabel={reduction (\%)}, title={(a) Leverage of single actions}, legend pos=north east, legend cell align=left]
\addplot[draw=none, name path=tl, forget plot] table[x=h, y=Tlo] {figs/data/timing_a.dat};\addplot[draw=none, name path=th, forget plot] table[x=h, y=Thi] {figs/data/timing_a.dat};
\addplot[fill=cOurs, fill opacity=0.15, draw=none, forget plot] fill between[of=tl and th];
\addplot[draw=none, name path=dl, forget plot] table[x=h, y=Dlo] {figs/data/timing_a.dat};\addplot[draw=none, name path=dh, forget plot] table[x=h, y=Dhi] {figs/data/timing_a.dat};
\addplot[fill=cGreen, fill opacity=0.15, draw=none, forget plot] fill between[of=dl and dh];
\addplot[cOurs, thick] table[x=h, y=Tmed] {figs/data/timing_a.dat};\addlegendentry{throttling window (6~h)}
\addplot[cGreen, thick] table[x=h, y=Dmed] {figs/data/timing_a.dat};\addlegendentry{debunk post ($Q/3$)}
\addplot[cGrey, thin, forget plot] coordinates {(1,0) (72,0)};
\nextgroupplot[xmode=log, xmin=0.85, xmax=28, xtick={1,3,6,12,24}, xticklabels={1,3,6,12,24}, xlabel={decision time (hours after posting)}, ylabel={median reduction (\%)}, title={(b) Achievable reduction by decision time}, legend pos=south west, legend cell align=left]
\addplot[cOurs, thick, mark=*, mark size=1.2pt] table[x=td, y=MEIS] {figs/data/timing_b.dat};\addlegendentry{MEIS}
\addplot[cOrange, thick, dashed, mark=*, mark size=1.2pt] table[x=td, y=SG] {figs/data/timing_b.dat};\addlegendentry{Struct.\ greedy}
\addplot[cOrange, thick, mark=square*, mark size=1.2pt] table[x=td, y=ETG] {figs/data/timing_b.dat};\addlegendentry{Exhaustive + greedy}
\addplot[cGrey, thick, dotted, mark=*, mark size=1.2pt] table[x=td, y=ASAP] {figs/data/timing_b.dat};\addlegendentry{ASAP}
\end{groupplot}
\end{tikzpicture}

%% file: sec_discussion.tex
\section{Discussion}\label{sec:discussion}

\emph{The Fourier view, made precise.} Daily attention is genuinely periodic, and a log-rhythm with four harmonics describes it far better than one harmonic. The propagation components are not periodic but act as filters, whose response the rhythm and ageing make depend on when an action is taken, and doubt suppresses spreading multiplicatively rather than cancelling it. This history-dependent nonlinearity, together with the window and post limits, is why the schedule has to be searched rather than read off the components, and why a greedy scheduler that commits to the best single action misses the split of the throttling budget.

\emph{Limitations.} The suppression and cross-excitation effects are estimated from observational data, the drop after a report could not be attributed to the platform, and the throttling strength is therefore an assumption; re-exposure by doubting reposts is a plausible mechanism that the data cannot confirm or separate from common shocks. Forecasts of a single cascade's size from its first hour are imprecise (supplementary material, Section~S2); the predicted benefits and timing recommendations therefore remain conditional on the fitted dynamics and may be affected by forecast error. The two streams come from a lexicon that is precise but incomplete, and neither measures belief. Injected debunks are modelled on observed doubting messages, whereas official rebuttals may suppress more or reach different audiences. The schedules are judged within the model and under generators outside it, but without a field experiment; the model ignores who reposts, and the Weibo data are from 2010--2014. Exhaustive enumeration of two windows remains ahead of MEIS, graded throttling levels and re-planning are not tested, and the general-purpose baselines were run without tuning.

\emph{Responsible use.} The scheduler could amplify a message as well as attenuate one; a deployment should disclose what is down-weighted and why, allow appeals and keep human review.

%% file: sec_conclusion.tex
\section{Conclusion}\label{sec:conclusion}
Viewing online public opinion as a superposition of propagation components, in the spirit of Fourier analysis, leads to a model that can be fitted and to a control problem that can be solved. The spectral--Hawkes decomposition separates the response to a rumor's original post, the waves that spreading and doubting messages trigger, the daily rhythm and the suppressive effect of visible doubt; fitted to Weibo cascades, it shows a multi-harmonic log-rhythm and a double-edged effect of doubt. On this model, choosing throttling windows and debunk posts is a structured, non-separable scheduling problem, and MEIS solves it efficiently: in the two main scenarios its mean reduction is within half a percentage point of exhaustive window enumeration with greedy debunking at a small fraction of the evaluations, and its leverage-guided start brings differential evolution to the same level. The schedules say: act at once, follow the rhythm of attention, and debunk sparingly and early, the last as long as debunks recruit doubting reposts. The ranking of search over whole schedules above structured greedy and rule-based ones survives the model errors tested, the fine order among the best optimizers does not. Field validation of the throttling and debunking effects, re-planning as cascades unfold and schedules that trade spreading against intervention cost are left to future work.

\section*{Acknowledgment}
An AI system, Claude (Anthropic), was used under the direction of the authors to implement the algorithms and the experiments and to help complete the manuscript. The authors take full responsibility for the content.